%% file: arxiv.tex
\documentclass[11pt,letterpaper]{article}

\usepackage[T1]{fontenc}
\usepackage[utf8]{inputenc}
\usepackage[margin=1in]{geometry}
\usepackage{lmodern}
\usepackage{microtype}
\usepackage{amsmath,amssymb,mathtools, comment}
\usepackage{graphicx}
\usepackage{booktabs}
\usepackage{float}
\usepackage{booktabs,makecell,multirow}
\usepackage{caption,subcaption}
\usepackage{xcolor}
\usepackage[round,authoryear]{natbib}
\usepackage[colorlinks=true,linkcolor=blue,citecolor=blue,urlcolor=blue]{hyperref}
\title{HydroFM: Toward a Hydrological Foundation Model through Process-Informed Adaptation}

\author{Yutong Bi\textsuperscript{1}, Xiaofeng Liu\textsuperscript{1,2}\thanks{Corresponding author: \href{mailto:xiaofeng.liu@umb.edu}{xiaofeng.liu@umb.edu}.}, Yuan Yang\textsuperscript{3},
Carson Dudley\textsuperscript{1},
Reiden Magdaleno\textsuperscript{1},\\
William S. Currie\textsuperscript{1}, and Samet Oymak\textsuperscript{1}\\[0.5em]
\small\textsuperscript{1}University of Michigan\quad
\textsuperscript{2}University of Massachusetts Boston\quad
\textsuperscript{3}University of California San Diego}
\date{}
\hypersetup{
  pdftitle={HydroFM: Toward a Hydrological Foundation Model through Process-Informed Adaptation},
  pdfauthor={Yutong Bi, Xiaofeng Liu, Yuan Yang, Carson Dudley, Reiden Magdaleno, William S. Currie, Samet Oymak}
}

\begin{document}
\maketitle

\input{arxiv_sections/abstract}
\input{arxiv_sections/introduction}
\input{arxiv_sections/data}

\input{arxiv_sections/architecture}

\input{arxiv_sections/methods}

\input{arxiv_sections/results}
\input{arxiv_sections/discussion}
\input{arxiv_sections/conclusions}
\input{arxiv_sections/acknowledgments}
\clearpage
\bibliographystyle{plainnat}
\bibliography{reference}
\clearpage
 \appendix
 \input{arxiv_sections/appendix}


\end{document}

%% file: arxiv_sections/abstract.tex
\begin{abstract}

Reliable streamflow prediction across diverse watersheds requires models that can generalize beyond the hydrological conditions represented in observational training data.
Although time-series foundation models offer broadly pretrained temporal representations, their effective adaptation to hydrological prediction and generalization beyond observed basins remain open challenges. We present HydroFM, a step toward a hydrological foundation model that combines general-purpose temporal pretraining, hydrology-specific architectural adaptation, and process-informed training. 
Training combines uncalibrated SWAT+ simulations from 56,011 watersheds across the CONUS alongside streamflow observations from 590 CAMELS basins, gradually shifting toward observed data. We evaluate 14-day probabilistic streamflow forecasts on temporally held-out observations and 1,788 unseen basins. HydroFM performs comparably to a task-specific encoder--decoder LSTM on the temporal holdout but achieves much higher skill at the unseen gauges. At day 14, median Nash--Sutcliffe efficiency is 0.713, compared with 0.599 for fine-tuned Chronos-2 and 0.364 for the LSTM. HydroFM also improves probabilistic scores relative to fine-tuned Chronos-2, although prediction intervals under-cover. Within a fixed training-window budget, simulations improve performance beyond the observational training basins while leaving temporal-holdout performance largely unchanged. Gains are largest in small basins and those most similar to the training set at day 1, but shift toward large, strongly regulated, and more novel basins at longer leads. These findings support process-informed adaptation as an important step toward hydrological foundation models.
\end{abstract}


%% file: arxiv_sections/introduction.tex
\section{Introduction}
\label{sec:introduction}
Reliable streamflow prediction is essential for protecting communities from floods, securing water supplies, and sustaining freshwater ecosystems. Deep learning has substantially advanced this capability by learning shared hydrological relationships across catchments, with applications extending from regional rainfall–runoff modelling to global flood forecasting \citep{shen2018transdisciplinary,kratzert2019toward,nearing2021role,nearing2024global,yang2025global}. Yet achieving reliable prediction across diverse river systems remains challenging. Rivers differ in climate, landscape, drainage area, and human regulation, and the catchments represented in observational training datasets capture only part of this diversity \citep{addor2020largesample}. A central challenge is therefore to develop models that can draw on broadly learned knowledge while adapting to hydrological conditions poorly represented in their training observations.

Regional long short-term memory (LSTM) networks demonstrate the potential of learning hydrological relationships across catchments. Trained on large-sample datasets, these models can outperform calibrated conceptual models and predict runoff in basins excluded from training \citep{kratzert2018rainfall,kratzert2019toward,lees2021benchmarking}. Conditioning on watershed attributes allows shared models to account for differences among catchments \citep{kratzert2019universal,park2025entity}, while recent discharge observations provide information about the current hydrological state \citep{feng2020enhancing,yang2025integration}. Basin characteristics can also be represented through embeddings learned from gridded hydroclimatic and physiographic inputs without discharge supervision during pretraining \citep{talha2026basin2vec}. However, the effectiveness of such models depends on the diversity of their training data \citep{kratzert2024never}. Pooling data from hydrologically different regions can improve prediction even at similar training-set sizes, suggesting that broader coverage contributes information beyond simply increasing the number of samples \citep{fang2022synergy}. CAMELS (Catchment Attributes and MEteorology for Large-sample Studies), a widely used benchmark, emphasizes catchments with limited human disturbance \citep{addor2017camels}, and models trained on reference basins can perform poorly when transferred to non-reference basins \citep{ouyang2021reservoirs}. Watershed attributes describe differences among rivers, but cannot supply examples of hydrological responses absent from the training records. Extending predictive capability thus requires both transferable representations and broader hydrological training coverage.

Foundation models offer a promising direction for addressing these needs. Through pretraining on broad datasets, they aim to provide representations that can be reused and adapted across settings and tasks \citep{bommasani2021opportunities}. Time-series foundation models, including Chronos, Chronos-2, TimesFM, and Moirai, extend this approach to temporal prediction by learning from diverse sequences \citep{ansari2024chronos,ansari2025chronos2,das2024decoder,woo2024moirai}. Emerging applications demonstrate their potential for hydrological prediction: a recent Chronos-2 evaluation in German catchments found that fine-tuning brought streamflow prediction performance close to that of an LSTM ensemble \citep{ansari2026chronos2}. However, general temporal pretraining alone does not establish a hydrological foundation model. Streamflow prediction requires connecting antecedent conditions with future meteorological forcing while accounting for differences in watershed response. Progress toward hydrological foundation models therefore depends on how effectively general representations can be specialized for hydrological prediction and extended beyond the basin types represented in observational training.

Process-based simulations offer a complementary means of expanding this training coverage and incorporating process knowledge into data-driven prediction \citep{reichstein2019deep}. By simulating discharge from meteorological forcing and watershed properties, they provide hydrological sequences for river systems whose observations are unavailable for model fitting. Simulation-assisted learning has improved lake temperature prediction \citep{read2019process}, and joint learning from simulated and observed data has also been explored in foundation models for aquatic systems \citep{yu2025pgfm,neog2026lakefm} and in other domains \citep{dudley2026mantis2}. However, simulations contain structural and parameter errors, particularly when they are not calibrated against local observations. Their availability at scale does not guarantee that they improve predictions of real systems. An important question is therefore whether uncalibrated process simulations can help adapt a pretrained time-series model to hydrological conditions poorly represented in observational training. 

Here we present HydroFM as a step toward a hydrological foundation model, combining general-purpose temporal pretraining, hydrological task adaptation, and joint learning from simulations and observations. A Chronos-2 encoder adapted with low-rank adapters represents historical discharge and meteorological conditions; a recurrent decoder translates these representations into predictions under meteorological forcing over the prediction horizon; and bounded conditioning incorporates watershed characteristics. Training combines observations from 590 CAMELS basins with uncalibrated SWAT+ simulations of 56,011 watersheds across the conterminous United States (CONUS). Process information enters through simulated training sequences rather than the equation-based constraints used in physics-informed learning \citep{karniadakis2021physics}. 

We evaluate HydroFM through probabilistic streamflow prediction at leads of 1--14 days on held-out periods in the 590 training basins and at 1,788 additional gauges whose discharge observations were excluded from training. Comparisons with regional LSTMs, zero-shot and fine-tuned time-series foundation models, and an observations-only HydroFM address three questions: (1) how effectively the proposed framework adapts general temporal representations for streamflow prediction; (2) whether uncalibrated process simulations improve prediction beyond the observational training basins; and (3) how these benefits vary with watershed attributes and hydrological regulation. Through this investigation, we examine a pathway toward hydrological foundation models that combines reusable temporal representations, hydrological task adaptation, and training coverage extending beyond observational networks.

%% file: arxiv_sections/data.tex
\section{Data}
\label{sec:data}


\paragraph{Streamflow observations and basin selection.}
Daily streamflow observations used for model training and evaluation were obtained from the U.S. Geological Survey (USGS; \url{https://waterdata.usgs.gov}). The 590 training basins were selected from the CAMELS dataset~\citep{newman2015camels,addor2017camels} based on data availability and completeness. For spatial transfer evaluation, additional USGS gauges were matched to their corresponding 12-digit Hydrologic Unit Code (HUC12) basins to evaluate the Soil and Water Assessment Tool (SWAT; \citep{arnold2012swat}) baseline. Gauges with a relative difference exceeding 10\% between reported drainage area and HUC12 basin area were excluded, and at least one year of valid daily observations during 2009--2019 was required. A similar matching and screening procedure was applied to the National Water Model (NWM; \citep{cosgrove2024noaa}), yielding 2,593 gauges satisfying the criteria for both models.
Further filtering for outlet matching and data completeness, followed by removal of CAMELS training basins, yielded 1,788 unseen basins for spatial transfer evaluation. The spatial distributions and characteristics of both sets are shown in Figure~\ref{fig:gauges}, with detailed selection criteria provided in Appendix~\ref{app:basin-selection}.

\begin{figure*}[!htbp]
    \centering
    \includegraphics[width=\textwidth]{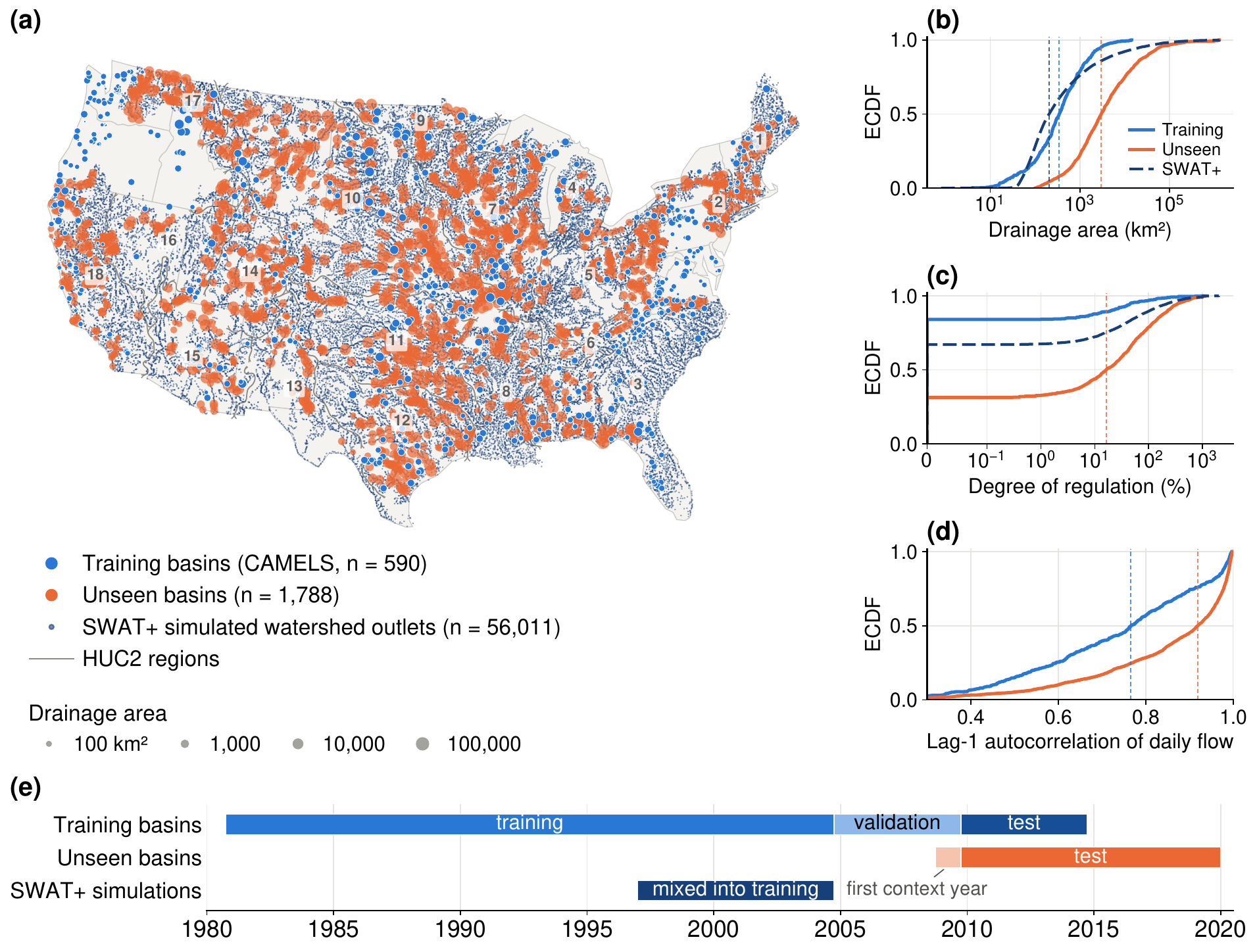}
    \caption{Study design. (a) Gauges of the 590 CAMELS training basins (blue) and of the 1,788 unseen basins (orange). Marker size scales with drainage area and small dark points mark the outlets of the 56,011 SWAT+ simulated HUC12 watersheds used in training. (b--d) Empirical cumulative distributions of drainage area, degree of regulation (upstream reservoir storage as a percentage of mean annual flow; symmetric log scale) and lag-1 autocorrelation of daily discharge over the test period. Vertical dashed lines indicate the medians. Shares without regulation are 84\% of the training basins, 31\% of the unseen basins and 67\% of the simulated watersheds. (e) Training, validation, and test periods of the training basins, the test period of the unseen basins, and the period of the SWAT+ simulations used in training.}
    \label{fig:gauges}
\end{figure*}


\paragraph{Meteorological forcing and watershed attributes.}
Meteorological inputs comprise six daily Daymet variables \citep{thornton2021daymet}: day length, precipitation, shortwave radiation, maximum and minimum temperature, and vapor pressure. Together with the sine and cosine of the day of year, these provide eight dynamic covariates. For the training basins, meteorological inputs are taken from the CAMELS forcing data; for the unseen basins, the same Daymet variables are aggregated over the upstream HUC12 networks. Inputs over the prediction horizon are observed Daymet values; all experiments therefore evaluate hindcasts with observed future weather.

Each basin is described by 192 static attributes: 189 HydroATLAS variables covering hydrology, physiography, climate, land cover, soils, geology, and anthropogenic influence \citep{linke2019hydroatlas}, together with drainage area and gauge latitude and longitude. For both training and unseen basins, attributes are extracted over the watershed boundaries. Following Caravan \citep{kratzert2023caravan}, attributes defined for individual HydroBASINS sub-basins are aggregated as area-weighted means over the watershed, while attributes that already summarize upstream conditions, such as reservoir volume, population count, and degree of regulation, are taken at the outlet. As a consistency check, upstream population count closely matched mean population density multiplied by drainage area, with a median ratio of 0.99, including for basins larger than 10,000~km$^2$. 

\paragraph{Process-based simulations.}

We supplement the observed records with daily discharge from the national SWAT+ model \citep{white2022nam}. The training data include simulations at the outlets of 56,011 HUC12 watersheds across the CONUS from 1 January 1997 to 30 September 2004. These simulations were not calibrated against observed discharge. Simulated training sequences use the same dynamic covariates and static variables as the observational sequences, with upstream attributes taken at each watershed outlet.

The simulations also expand the range of basin sizes and regulation represented in training (Figure~\ref{fig:gauges}b,c). Fourteen percent of simulated watersheds exceed the 95th percentile of CAMELS training-basin area (2,946~km$^2$), and 3,594 exceed the largest training basin. Regulated watersheds account for 33\% of the simulation set, compared with 16\% of the CAMELS training set.

%% file: arxiv_sections/architecture.tex
\section{HydroFM Architecture}
\label{sec:architecture}

\begin{figure}[H]
    \centering
    \includegraphics[width=\textwidth]{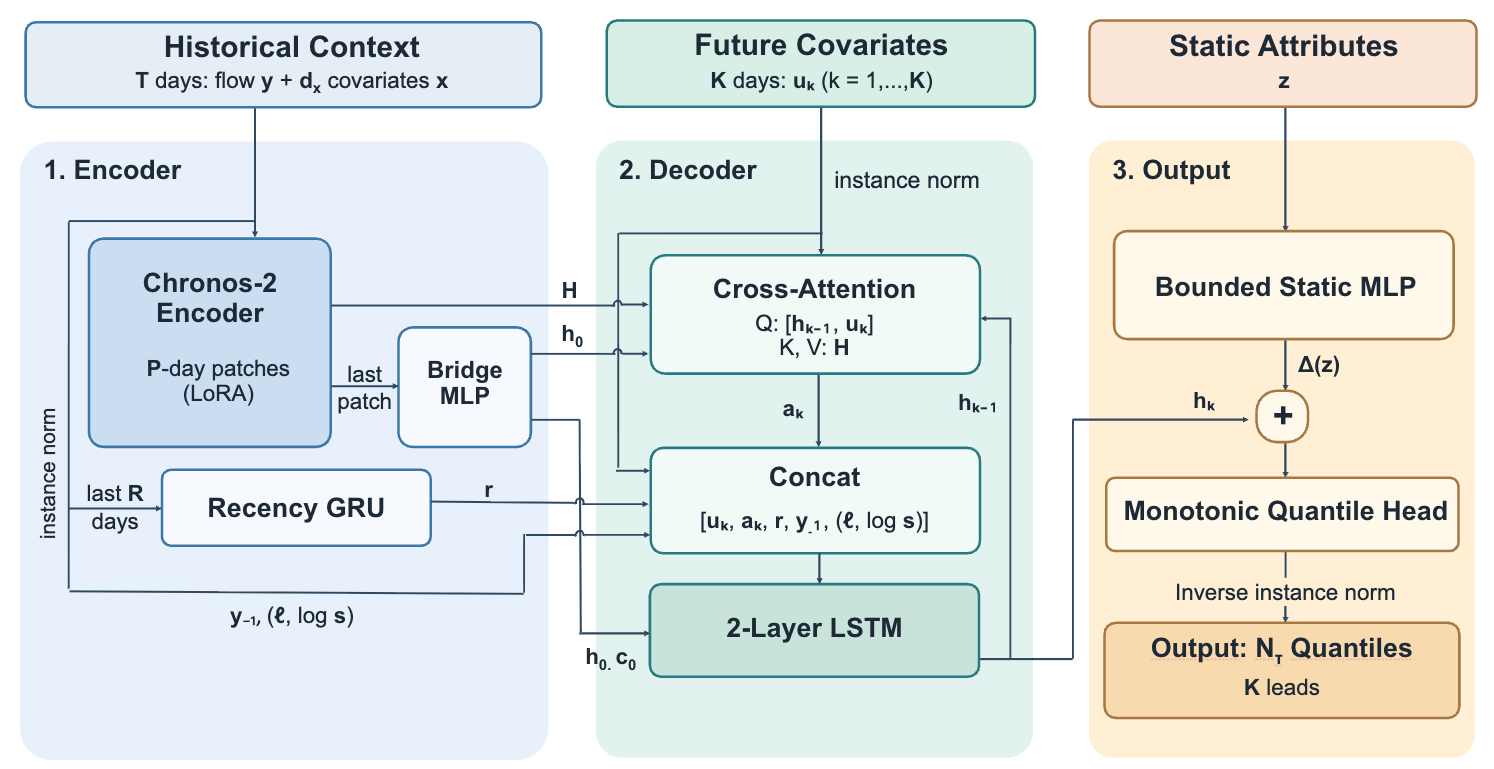}
    \caption{Overview of HydroFM. Historical flow and dynamic covariates are encoded by a pretrained Chronos-2 model, while a GRU captures recent observations at daily resolution. For each forecast lead, a recurrent decoder combines known future covariates, cross-attention over historical patch representations, and context-derived features. Static basin attributes contribute a bounded correction after the recurrent update, and a monotonic quantile head produces probabilistic forecasts.}
    \label{fig:architecture}
\end{figure}

The HydroFM architecture combines a pretrained Chronos-2 encoder~\citep{ansari2025chronos2} with a recurrent decoder for lead-specific probabilistic prediction. As illustrated in Figure~\ref{fig:architecture}, the architecture comprises three components: \emph{multi-scale context encoding}, \emph{future-conditioned recurrent decoding}, and \emph{static-corrected quantile forecasting}. The first represents long-range context and recent dynamics at different temporal resolutions; the second retrieves historical information separately for each forecast lead; and the third incorporates time-invariant basin information without modifying the recurrent transition.

In this study, we apply HydroFM to probabilistic streamflow forecasting with a historical context of $T=365$ days, a forecast horizon of $K=14$ days, $d_x=8$ dynamic covariates, and $d_z=192$ static basin attributes. The encoder uses patches of length $P=16$, the recency branch observes the latest $R=16$ days, and the model predicts $N_\tau=21$ quantiles per lead.

\subsection{Multi-Scale Context Encoding}
\label{sec:arch-encoder}

\paragraph{Pretrained historical encoder.}
The historical input consists of target flow $y_{1:T}$ and dynamic covariates $\mathbf{x}_{1:T}\in\mathbb{R}^{T\times d_x}$, passed jointly to the pretrained Chronos-2 encoder~\citep{ansari2025chronos2}. Chronos-2 uses temporal and cross-series attention to capture dependencies within and across input channels. We retain the target channel's $N=\lceil T/P\rceil$ patch representations $\mathbf{H}\in\mathbb{R}^{N\times768}$, with the final patch state denoted by $\mathbf{h}^{\mathrm{enc}}\in\mathbb{R}^{768}$, and discard the original forecasting head.

We adapt the encoder using low-rank adaptation (LoRA)~\citep{hu2022lora} on the query, key, value, and output projections of its attention modules. The pretrained backbone remains frozen, while the LoRA adapters and newly introduced HydroFM modules are trained jointly.

\paragraph{Recurrent-state initialization.}
The final target patch representation $\mathbf{h}^{\mathrm{enc}}$ is passed through layer normalization and a two-layer MLP (768$\rightarrow$512$\rightarrow$512, with SiLU activation) to initialize the hidden and cell states of the two-layer LSTM decoder:
\begin{equation}
\bigl[\mathbf{h}^{(1)}_0;\mathbf{h}^{(2)}_0;\mathbf{c}^{(1)}_0;\mathbf{c}^{(2)}_0\bigr]
=\operatorname{Bridge}\!\left(\operatorname{LN}(\mathbf{h}^{\mathrm{enc}})\right).
\label{eq:riverfm-bridge}
\end{equation}
The 512-dimensional output is split into four 128-dimensional states.

\paragraph{Daily recency and context features.}
To complement the patch-level representations with recent daily dynamics, a GRU~\citep{cho2014gru} processes the latest $R$ days of normalized flow and dynamic covariates. Its final hidden state $\mathbf{r}\in\mathbb{R}^{64}$ summarizes recent observations at daily resolution.

Additional context features include the latest normalized
flow $y_{-1}$ (corresponding to the final observation \(y_T\)) and an 18-dimensional vector of window
statistics $\mathbf{m}$, containing the means and scales
of the target and dynamic covariates. These statistics retain information about the original levels and variability of the input channels. The recency representation and context features are shared across forecast leads.

\subsection{Future-Conditioned Recurrent Decoding}
\label{sec:arch-decoder}

The decoder generates forecasts sequentially for leads $k=1,\ldots,K$, using known future covariates $\mathbf{u}_k\in\mathbb{R}^{d_x}$ normalized with historical window statistics, denoted by $\tilde{\mathbf{u}}_k$.

\paragraph{Lead-wise cross-attention.}
Rather than relying solely on the initial recurrent state to summarize historical information, we introduce lead-wise cross-attention to provide direct access to the encoder's patch representations. At each lead $k$, the query combines the previous top-layer LSTM hidden state with the current future covariates, while keys and values are derived from the historical memory $\mathbf{H}$:
\begin{equation}
    \mathbf{q}_k=W_q[\mathbf{h}^{(2)}_{k-1};\tilde{\mathbf{u}}_k],\qquad
    \mathbf{a}_k=\operatorname{MHA}(\mathbf{q}_k,\mathbf{H},\mathbf{H}).
    \label{eq:riverfm-attn}
\end{equation}
Here, $\operatorname{MHA}$ denotes multi-head attention~\citep{vaswani2017attention}, producing $\mathbf{a}_k\in\mathbb{R}^{128}$. By conditioning attention on both the recurrent state and future meteorological conditions, the decoder can selectively retrieve different historical information for each forecast lead.

\paragraph{Lead-wise recurrent update.}
The attention output is combined with the future covariates, recency representation, latest normalized flow, and window statistics:
\begin{equation}
    \mathbf{g}_k=
    [\tilde{\mathbf{u}}_k;\mathbf{a}_k;\mathbf{r};y_{-1};\mathbf{m}]
    \in\mathbb{R}^{219}.
    \label{eq:riverfm-dec-input}
\end{equation}
A two-layer LSTM~\citep{hochreiter1997lstm} with hidden size 128 updates its recurrent state at each forecast lead. The resulting top-layer hidden state $\mathbf{h}^{(2)}_k$ conditions the next lead's attention query and is used for prediction. The recurrence does not use previous predicted flow values as inputs. Static basin attributes are incorporated separately after the recurrent update.

\subsection{Static-Corrected Quantile Forecasting}
\label{sec:arch-output}

\paragraph{Bounded static correction.}
Static basin attributes $\mathbf{z}\in\mathbb{R}^{d_z}$ are incorporated after the recurrent update, rather than directly entering the LSTM gates. The standardized attributes are first soft-clipped to limit extreme values, then passed through an MLP to produce a bounded residual correction:
\begin{equation}
    \Delta(\mathbf{z})=
    0.25\tanh\!\left(
    \operatorname{MLP}_{\mathrm{static}}(\bar{\mathbf{z}})
    \right),
    \label{eq:riverfm-static}
\end{equation}
where $\bar{\mathbf{z}}$ denotes the soft-clipped attributes. The scaling factor bounds each correction component by 0.25, limiting the influence of static attributes on the recurrent representation. The corrected hidden state is then given by
\begin{equation}
    \mathbf{h}^{\mathrm{out}}_k
    =\mathbf{h}^{(2)}_k+\Delta(\mathbf{z}).
    \label{eq:riverfm-static-add}
\end{equation}
Because the correction is applied after the recurrent update, basin-specific information affects the output predictions without altering the hidden states propagated across forecast leads.

\paragraph{Monotonic quantile head.}
A shared prediction head maps $\mathbf{h}^{\mathrm{out}}_k$ to $N_\tau=21$ quantiles at each forecast lead. The median is predicted directly, while the remaining quantiles are constructed through cumulative positive increments using softplus, ensuring that the predicted quantiles are monotonically ordered.

\paragraph{Inverse normalization and objective.}
Predicted quantiles are transformed from the decoder-normalized scale back to the globally standardized log-discharge space using the historical target statistics. The model is trained using the scaled pinball loss employed by Chronos-2~\citep{ansari2025chronos2}:
\begin{equation}
    \rho_\tau(y,\hat q)
    =2\left|(y-\hat q)
    \bigl(\mathbb{1}[y\leq\hat q]-\tau\bigr)\right|.
    \label{eq:riverfm-loss}
\end{equation}
Missing targets are masked out, and the loss is averaged over valid forecast days, summed across quantile levels, and averaged over the batch. At inference, the median provides point predictions, while the full set of quantiles characterizes predictive uncertainty.

%% file: arxiv_sections/methods.tex
\section{Experiments}
\label{sec:experiments}

We evaluate HydroFM on 14-day probabilistic streamflow forecasting under temporal holdout and spatial transfer settings. We compare HydroFM with supervised forecasting models, zero-shot and fine-tuned time-series foundation models, and HydroFM-obs, an observation-only variant of the same architecture. This section describes data preprocessing, evaluation protocols, comparison methods, training, and model selection, with additional implementation details provided in Appendix~\ref{app:experimental-details}.

\subsection{Data Preprocessing}
\label{sec:preprocessing}

All models use the same underlying daily records, with input formatting adapted to each architecture. Global normalization statistics are computed from training data and kept fixed for validation and testing.

\paragraph{Streamflow.}
Observed discharge is converted to specific discharge (mm/day), log-transformed, and standardized using training-period statistics:
\begin{equation}
    y_t = \frac{\log(q_t+0.01)-\mu_q}{\sigma_q},
    \label{eq:flow-preprocessing}
\end{equation}
where $q_t$ denotes specific discharge and $\mu_q$ and $\sigma_q$ are the mean and standard deviation of log-transformed discharge over the corresponding training data. Observed and simulated streamflow are normalized separately using statistics from their respective training sets. Predictions are converted back to discharge in cfs for evaluation.

\paragraph{Dynamic and static covariates.}
The eight dynamic covariates comprise six Daymet meteorological variables and two cyclical day-of-year features. Meteorological variables are standardized using training-period statistics, with a logarithmic transformation applied to precipitation. Day-of-year is represented by sine and cosine features. Detailed transformations are provided in Appendix~\ref{app:preprocessing-details}. The 192 static basin attributes described in Section~\ref{sec:data} are standardized separately for observed and simulated basins using their respective training-set statistics. Missing values and constant features are represented by zero after standardization.

\paragraph{Missing observations.}
Short gaps in meteorological covariates and discharge are interpolated for model inputs, while longer gaps remain missing. Forecast examples require complete historical inputs after preprocessing, and evaluation is restricted to days with observed discharge. Further details are provided in Appendix~\ref{app:preprocessing-details}.

\subsection{Evaluation Protocol}
\label{sec:exp-protocol}

\paragraph{Temporal holdout evaluation.}
For the 590 CAMELS training basins, we use October 1, 1980--September 30, 2004 for training, October 1, 2004--September 30, 2009 for validation, and October 1, 2009--September 30, 2014 for testing. Each forecast uses 365 days of historical observations to predict the following 14 days. Training targets are restricted to the training period. During validation and testing, forecast origins advance daily, with targets restricted to the corresponding evaluation period while historical contexts may extend into preceding periods. Known future covariates are provided where supported, but future observed discharge is never used as input.

\paragraph{Spatial transfer evaluation.}
We evaluate the checkpoints selected on CAMELS on the 1788 unseen basins without further training or adaptation. Forecast origins span October 1, 2009--December 31, 2019, with historical records available from October 1, 2008. The context length, forecast horizon, and evaluation procedure are identical to those used for temporal holdout evaluation.

\subsection{Process-Informed Training}
\label{sec:exp-simulation}

HydroFM incorporates SWAT+ simulated discharge alongside observed CAMELS records to adapt the pretrained time-series model to a broader range of hydrological conditions. Training windows are sampled from both sources, with the proportion of simulated examples decreasing linearly from 70\% at the beginning of training to zero at the final update. This schedule leverages process-based simulations to broaden training coverage while progressively emphasizing observed discharge. To isolate the contribution of process-based simulations, we train \emph{HydroFM-obs} using only observed discharge, while keeping the architecture and training budget identical to HydroFM. Both variants are selected and evaluated using observed discharge.

\subsection{Comparison Methods}
\label{sec:exp-baselines}

\paragraph{Task-specific forecasting models.}
We include three models trained from scratch on observed CAMELS records. \emph{MultiHeadForecastLSTM}, implemented in NeuralHydrology~\citep{kratzert2022neuralhydrology}, encodes historical observations with an LSTM and directly predicts the full forecast horizon without recurrent rollout. \emph{Encoder--Decoder LSTM} uses a two-layer recurrent encoder and a lead-wise recurrent decoder conditioned on known future covariates. Both LSTM baselines have hidden size 128 and use a monotonic 21-quantile prediction head. 
\emph{PatchTST (adapted)} builds on the patch-based Transformer~\citep{nie2023patchtst}, using a channel-mixing configuration with additional inputs for known future covariates and static basin attributes. Our implementation produces 21 monotonic quantiles.

\paragraph{Time-series foundation models.}
We evaluate \emph{Chronos-2}~\citep{ansari2025chronos2} and
\emph{TimesFM-3}~\citep{das2024decoder,jain2026timesfm3}
in both zero-shot and fine-tuned settings. Neither model
natively supports static basin attributes. Fine-tuning uses
low-rank adaptation (LoRA)~\citep{hu2022lora}, with the
pretrained backbone frozen. Chronos-2 predicts 21 quantiles,
whereas TimesFM-3 predicts nine native quantiles.

Further architectural and training details are provided in Appendix~\ref{app:baseline-details}.

\subsection{Evaluation Metrics}
\label{sec:exp-metrics}

We evaluate forecasting performance using three primary metrics: Nash--Sutcliffe efficiency (NSE)~\citep{nash1970river}, modified Kling--Gupta efficiency (KGE$'$)~\citep{kling2012kge}, and the continuous ranked probability score (CRPS)~\citep{gneiting2007proper}. All metrics are computed on discharge in cfs. For each gauge and forecast lead, scores are calculated over days with valid observations and predictions, and the median across gauges is reported. Point-forecast metrics use the predicted median.

\paragraph{Nash--Sutcliffe efficiency (NSE).}
For observed discharge $y_t$, median prediction $\hat y_t$, and the mean observed discharge $\bar y$ over valid days, NSE is defined as
\begin{equation}
    \mathrm{NSE}
    =1-\frac{\sum_t(y_t-\hat y_t)^2}
    {\sum_t(y_t-\bar y)^2}.
    \label{eq:exp-nse}
\end{equation}
Higher NSE indicates better predictive accuracy, with a value of one corresponding to perfect predictions.

\paragraph{Modified Kling--Gupta efficiency (KGE$'$).}
KGE$'$ evaluates correlation, bias, and relative variability between observed and predicted discharge:
\begin{equation}
    \mathrm{KGE}'
    =1-\sqrt{(r-1)^2+(\gamma-1)^2+(\beta-1)^2},
    \label{eq:exp-kgeprime}
\end{equation}
where $r$ is the Pearson correlation, $\beta=\mu_{\hat y}/\mu_y$ is the mean ratio, and $\gamma=(\sigma_{\hat y}/\mu_{\hat y})/(\sigma_y/\mu_y)$ is the coefficient-of-variation ratio. The means and standard deviations are computed over the same valid days. Higher KGE$'$ indicates better agreement, with an optimum of one.

\paragraph{Continuous ranked probability score (CRPS).}
We evaluate probabilistic forecasts using a quantile-based approximation of CRPS. For an observation $y$ and predicted quantiles $\hat q_\tau$ at levels $\tau\in\mathcal{T}_\tau$, we compute
\begin{equation}
    \widehat{\mathrm{CRPS}}(y,\hat{\mathbf q})
    =\frac{2}{|\mathcal{T}_\tau|}
    \sum_{\tau\in\mathcal{T}_\tau}
    \max\!\left\{
    \tau(y-\hat q_\tau),
    (\tau-1)(y-\hat q_\tau)
    \right\}.
    \label{eq:exp-crps}
\end{equation}
Daily scores are averaged within each gauge and forecast lead, with lower values indicating better probabilistic accuracy. We use a common grid of 21 quantile levels, interpolating TimesFM-3's nine native quantiles at levels $0.1,\ldots,0.9$ and holding endpoint values constant outside this range.

The main results report NSE, KGE$'$, and CRPS at forecast leads 1, 7, and 14. Additional evaluation metrics and implementation details are provided in Appendices~\ref{app:metric-definitions}~and~\ref{app:additional-results}.

\subsection{Training and Model Selection}
\label{sec:exp-training}

All trainable models are trained for 800,000 updates using the pinball loss, with missing target observations masked. Models predict 21 quantile levels, except for TimesFM-3, which uses its nine native levels. Zero-shot baselines are evaluated directly using their released pretrained weights. Model-specific training configurations, including optimizers, learning rates, batch sizes, and learning-rate schedules, are detailed in Appendix~\ref{app:baseline-details}.

For each trained model, we select the checkpoint maximizing the mean lead-wise median NSE on the CAMELS validation set:
\begin{equation}
    S_{\mathrm{val}}
    =\frac{1}{K}\sum_{k=1}^{K}
    \operatorname{median}_{g}\,\mathrm{NSE}_{g,k},
    \qquad K=14.
    \label{eq:exp-selection}
\end{equation}
The CAMELS test period and unseen basins are excluded from model selection. All trainable models, including HydroFM and HydroFM-obs, are selected using the same criterion.

\subsection{Basin-level diagnostic analyses}
\label{sec:diagnostic}

\paragraph{Attribute novelty and basin groups.}
We quantify attribute novelty using 180 continuous watershed attributes, excluding categorical attributes and gauge coordinates. Missing values are replaced with the corresponding training basin medians. Attributes with skewness greater than 2 in the training basins are transformed using $\log(1+x)$ if their values are non-negative across all analyzed basins. Each attribute is then standardized using its training basin mean and standard deviation. We fit principal component analysis to the 590 training basins and retain 23 components, which together explain 90\% of the variance.

A basin's attribute novelty is defined as its mean Euclidean distance to the five nearest training basins in this principal component space. When calculating novelty for a training basin, we exclude that basin from its own neighbors. The 95th percentile of the resulting training basin novelty distribution serves as a reference threshold. For grouped comparisons, we divide the unseen basins into five quintiles based on their own novelty distribution, from the most similar (N1) to the most novel (N5).

We also group unseen basins by regulation and drainage area. Regulation is measured by the HydroATLAS degree of regulation: basins with a value of zero are classified as unregulated, and those with positive values are split at their median into weakly and strongly regulated groups. Values equal to the median are assigned to the weakly regulated group. The median is 461 in the raw HydroATLAS field, equivalent to 46.1\%. Drainage area groups are separated at 500, 2,500, and 10,000~km$^2$.

\paragraph{Discharge dynamics.}
We characterize discharge dynamics using observed flows during the evaluation period, retaining gauges with at least 365 days of observations. Both descriptors use only observations on consecutive calendar days; gaps are not bridged. Let $\mathcal{P}$ denote the dates for which both $q_t$ and $q_{t-1}$ are observed. Richards--Baker flashiness \citep{baker2004flashiness} is calculated as
\begin{equation}
    \mathrm{Flashiness}
=
\frac{\sum_{t\in\mathcal{P}} |q_t-q_{t-1}|}
     {\sum_{t\in\mathcal{P}} q_t},
\end{equation}

and lag-1 autocorrelation is the Pearson correlation between $q_{t-1}$ and $q_t$ over the same pairs. These descriptors summarize discharge dynamics during the evaluation period and are used for retrospective analysis.

%% file: arxiv_sections/results.tex
\section{Results}
\label{sec:results}

We evaluate HydroFM under temporal holdout and spatial transfer settings, reporting median gauge-level NSE, KGE$'$, and CRPS at forecast leads 1, 7, and 14. Comparisons include task-specific forecasting models, zero-shot and fine-tuned time-series foundation models, and HydroFM-obs. Additional results across all forecast leads and evaluation metrics are provided in Appendix Figures~\ref{fig:nine-models-590} and~\ref{fig:nine-models-1788}.

\begin{table}[H]
\centering
\small
\setlength{\tabcolsep}{4pt}

\caption{Median gauge-level NSE, KGE$'$, and CRPS at forecast leads 1, 7, and 14 on the CAMELS training basins during the temporal holdout period. Higher NSE and KGE$'$ and lower CRPS indicate better performance. The best and second-best values in each column are shown in bold and underlined, respectively.}

\label{tab:eight-lead-1-7-14}
\begin{tabular}{l ccc ccc ccc}
\toprule
& \multicolumn{3}{c}{NSE $\uparrow$} & \multicolumn{3}{c}{KGE$'$ $\uparrow$} & \multicolumn{3}{c}{CRPS $\downarrow$} \\
\cmidrule(lr){2-4} \cmidrule(lr){5-7} \cmidrule(lr){8-10}
Model & 1 & 7 & 14 & 1 & 7 & 14 & 1 & 7 & 14 \\
\midrule
MultiHeadForecastLSTM & 0.608 & 0.222 & 0.209 & 0.656 & 0.276 & 0.265 & 19.82 & 41.08 & 50.98 \\
Encoder--Decoder LSTM & 0.855 & \textbf{0.806} & \textbf{0.794} & 0.873 & \textbf{0.840} & \textbf{0.822} & 13.95 & 21.91 & \textbf{22.86} \\
PatchTST (adapted) & 0.732 & 0.645 & 0.501 & 0.711 & 0.698 & 0.562 & 18.85 & 27.46 & 33.45 \\
Chronos-2 (zero-shot) & 0.434 & 0.231 & 0.166 & 0.690 & 0.335 & 0.262 & 48.13 & 69.29 & 94.08 \\
Chronos-2 (fine-tuned) & 0.800 & 0.691 & 0.643 & 0.830 & 0.774 & 0.726 & 19.44 & 31.98 & 40.36 \\
TimesFM-3 (zero-shot) & 0.636 & 0.112 & 0.034 & 0.773 & 0.440 & 0.386 & 21.70 & 61.41 & 77.31 \\
TimesFM-3 (fine-tuned) & 0.771 & 0.588 & 0.537 & 0.834 & 0.685 & 0.655 & 16.76 & 32.23 & 35.64 \\
HydroFM-obs & \underline{0.857} & 0.791 & 0.772 & \underline{0.879} & 0.827 & \underline{0.813} & \underline{13.87} & \underline{21.62} & \underline{23.00} \\
HydroFM & \textbf{0.859} & \underline{0.795} & \underline{0.779} & \textbf{0.885} & \underline{0.833} & 0.812 & \textbf{13.83} & \textbf{21.61} & 23.46 \\
\bottomrule
\end{tabular}
\end{table}

\subsection{Zero-Shot and Fine-Tuned Foundation Models}
\label{sec:results-zeroshot-ft}

We first examine the effect of fine-tuning pretrained time-series foundation models on the CAMELS temporal holdout (Table~\ref{tab:eight-lead-1-7-14}). Both Chronos-2 and TimesFM-3 show substantial improvements over their zero-shot counterparts. For Chronos-2, NSE increases from 0.434 to 0.800 at lead 1 and from 0.166 to 0.643 at lead 14. Similarly, TimesFM-3 improves from 0.636 to 0.771 at lead 1 and from 0.034 to 0.537 at lead 14. Fine-tuning also improves probabilistic accuracy, reducing lead-14 CRPS from 94.08 to 40.36 cfs for Chronos-2 and from 77.31 to 35.64 cfs for TimesFM-3.

Despite these gains, both fine-tuned foundation models are outperformed by the Encoder--Decoder LSTM and HydroFM in NSE and KGE$'$ at all three reported leads. This suggests that adapting pretrained time-series representations to the target domain is beneficial, but fine-tuning alone does not match the performance of architectures designed for hydrological forecasting.

\subsection{Temporal Holdout Performance}
\label{sec:results-camels}

Table~\ref{tab:eight-lead-1-7-14} summarizes the temporal holdout results on the CAMELS training basins. HydroFM achieves the best performance across all three primary metrics at lead 1, with an NSE of 0.859, KGE$'$ of 0.885, and CRPS of 13.83 cfs. At longer forecast horizons, its performance is comparable to that of the Encoder--Decoder LSTM. At lead 14, HydroFM attains an NSE of 0.779 and CRPS of 23.46 cfs, compared with 0.794 and 22.86 cfs for the LSTM. Overall, HydroFM performs competitively with strong task-specific forecasting models on the temporal holdout evaluation.

HydroFM and HydroFM-obs perform similarly in this setting. At lead 14, their NSE values are 0.779 and 0.772, respectively, while HydroFM-obs achieves slightly lower CRPS. These results suggest that incorporating simulated streamflow has a limited and metric-dependent effect on previously observed basins. We next examine its contribution to spatial generalization on unseen basins.

\subsection{Spatial Transfer to Unseen Basins}
\label{sec:results-ood}

We evaluate spatial generalization on 1,788 unseen basins without further training or adaptation. As shown in Table~\ref{tab:eight-lead-1-7-14-1788}, HydroFM achieves the best performance across all reported metrics and forecast leads. At lead 14, it attains an NSE of 0.713 and KGE$'$ of 0.790, substantially outperforming the Encoder--Decoder LSTM, which achieves 0.364 and 0.606, respectively. This gap is considerably larger than in the temporal holdout setting. HydroFM also outperforms the fine-tuned foundation models, including Chronos-2, which achieves a lead-14 NSE of 0.599 and KGE$'$ of 0.744.

\begin{table}[H]
\centering
\small
\setlength{\tabcolsep}{4pt}
\caption{Median gauge-level NSE, KGE$'$, and CRPS at forecast leads 1, 7, and 14 on the 1,788 unseen basins, without further training or adaptation. Higher NSE and KGE$'$ and lower CRPS indicate better performance. The best and second-best values in each column are shown in bold and underlined, respectively.}
\label{tab:eight-lead-1-7-14-1788}
\begin{tabular}{l ccc ccc ccc}
\toprule
& \multicolumn{3}{c}{NSE $\uparrow$} & \multicolumn{3}{c}{KGE$'$ $\uparrow$} & \multicolumn{3}{c}{CRPS $\downarrow$} \\
\cmidrule(lr){2-4} \cmidrule(lr){5-7} \cmidrule(lr){8-10}
Model & 1 & 7 & 14 & 1 & 7 & 14 & 1 & 7 & 14 \\
\midrule
MultiHeadForecastLSTM & 0.701 & 0.247 & 0.168 & 0.712 & 0.330 & 0.282 & 112.93 & 231.49 & 305.61 \\
Encoder--Decoder LSTM & 0.708 & 0.451 & 0.364 & 0.784 & 0.658 & 0.606 & 90.08 & 166.63 & 191.38 \\
PatchTST (adapted) & 0.781 & 0.583 & 0.523 & 0.788 & 0.683 & 0.613 & 85.83 & 142.60 & 165.45 \\
Chronos-2 (zero-shot) & 0.767 & 0.309 & 0.191 & 0.851 & 0.473 & 0.348 & 171.64 & 290.77 & 442.07 \\
Chronos-2 (fine-tuned) & 0.861 & 0.672 & 0.599 & 0.891 & 0.798 & 0.744 & 79.80 & 164.76 & 254.75 \\
TimesFM-3 (zero-shot) & 0.862 & 0.312 & 0.245 & \underline{0.907} & 0.575 & 0.482 & 63.48 & 236.38 & 285.97 \\
TimesFM-3 (fine-tuned) & 0.864 & 0.549 & 0.488 & 0.902 & 0.678 & 0.615 & 59.31 & 141.36 & 164.19 \\
HydroFM-obs & \underline{0.868} & \underline{0.713} & \underline{0.664} & 0.903 & \underline{0.814} & \underline{0.774} & \underline{58.65} & \underline{114.79} & \underline{130.19} \\
HydroFM & \textbf{0.897} & \textbf{0.763} & \textbf{0.713} & \textbf{0.911} & \textbf{0.828} & \textbf{0.790} & \textbf{52.17} & \textbf{102.37} & \textbf{119.44} \\
\bottomrule
\end{tabular}
\end{table}

The benefit of incorporating simulated streamflow is more pronounced in spatial transfer than in temporal holdout evaluation. HydroFM outperforms HydroFM-obs in NSE, KGE$'$, and CRPS at all three reported leads. At lead 14, NSE increases from 0.664 to 0.713, while CRPS decreases from 130.19 to 119.44 cfs. These results suggest that process-based simulations provide complementary training information that improves generalization beyond the observational training basins.

\begin{figure}[H]
\centering
\includegraphics[width=\linewidth]{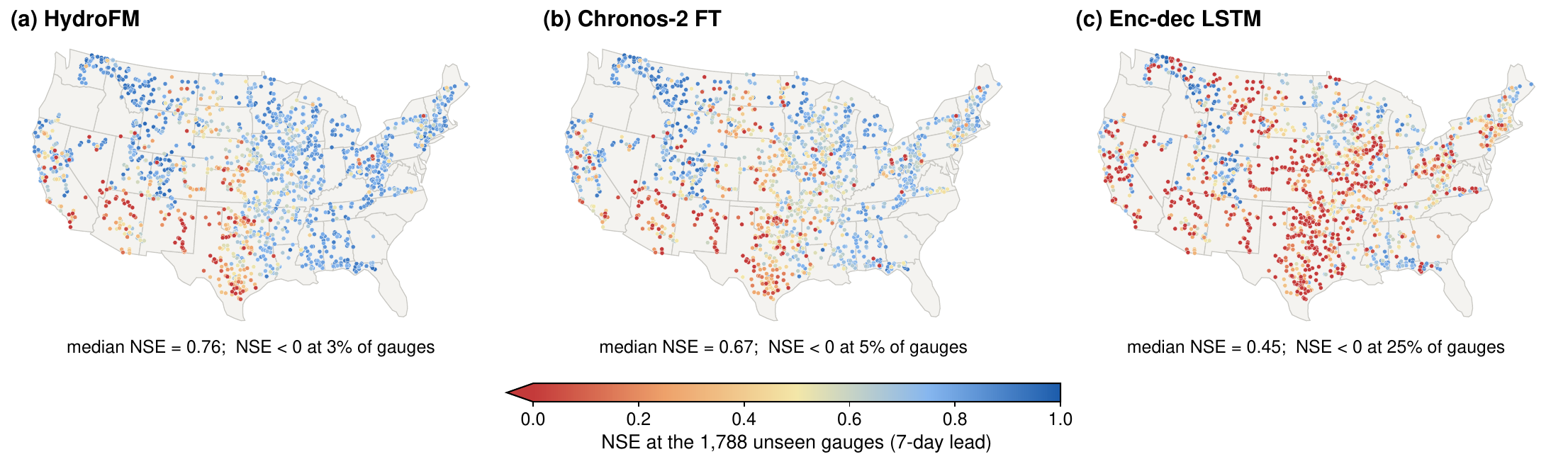}
\caption{Spatial distribution of 7-day lead NSE for (a) HydroFM, (b) Chronos-2 FT, and (c) Encoder--Decoder LSTM across the 1,788 unseen basins. Each point represents a USGS gauge, colored by its NSE, with warmer colors indicating lower performance. Panel annotations report the median gauge-level NSE and the percentage of gauges with negative NSE.}
\label{fig:spatial-nse-map}
\end{figure}

The spatial distribution of lead-7 NSE further illustrates the differences among models (Figure~\ref{fig:spatial-nse-map}). HydroFM achieves negative NSE at only 3\% of unseen gauges, compared with 5\% for fine-tuned Chronos-2 and 25\% for the Encoder--Decoder LSTM.

\begin{figure}[H]
\centering
\includegraphics[width=0.9\linewidth]{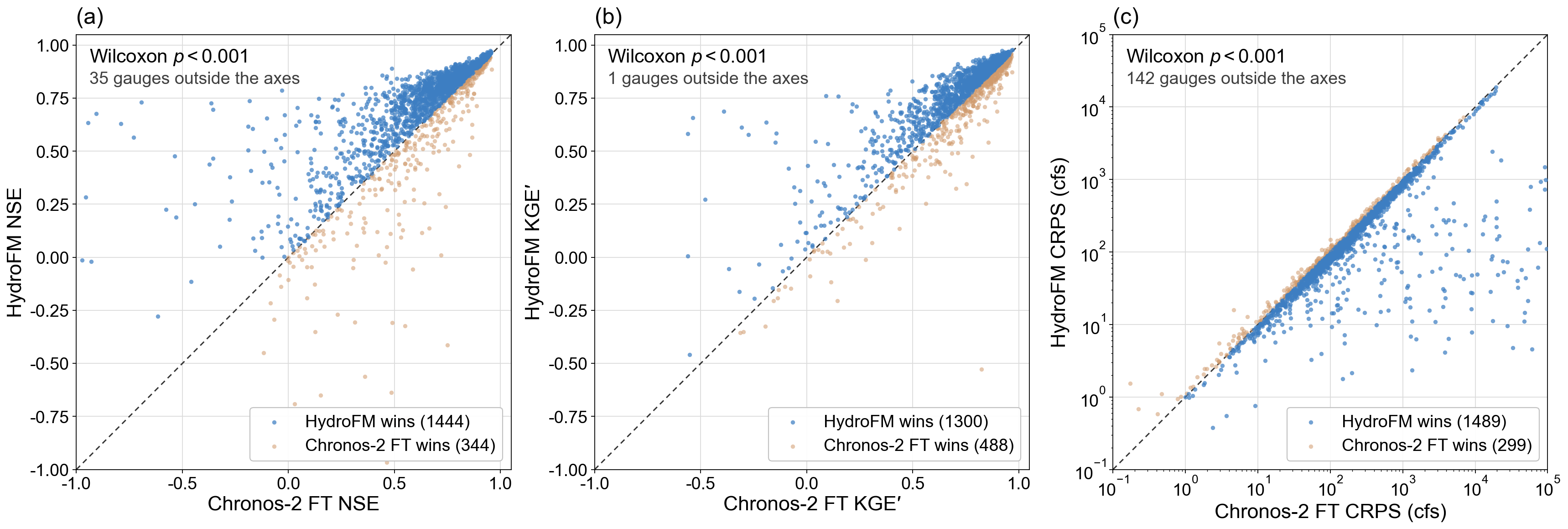}
\caption{Gauge-level comparison of HydroFM and fine-tuned Chronos-2 on the 1,788 unseen basins. Each point represents the mean score across 14 forecast leads for one gauge. The dashed line indicates equal performance; points above the line favor HydroFM for NSE and KGE$'$, while points below the line favor HydroFM for CRPS. Win counts include gauges outside the plotted axes. Wilcoxon signed-rank tests are performed on paired gauge-level scores.}
\label{fig:chronos-hydrofm-mean}
\end{figure}

To assess whether the aggregate improvements extend across individual basins, Figure~\ref{fig:chronos-hydrofm-mean} compares HydroFM with fine-tuned Chronos-2 at the gauge level. Both models share the same pretrained backbone but differ in their downstream architectures and training strategies. 
Based on scores averaged across the 14 forecast leads for each gauge, HydroFM outperforms fine-tuned Chronos-2 on 80.8\%, 72.7\%, and 83.3\% of unseen basins in NSE, KGE$'$, and CRPS, respectively.
 Paired Wilcoxon signed-rank tests~\citep{wilcoxon1945} yield $p<0.001$ for all three metrics. These results show that HydroFM's advantage is widespread across unseen basins rather than concentrated in a small subset. Lead-specific comparisons are provided in Appendix Figure~\ref{fig:chronos-hydrofm-lead}.

\begin{figure}[H]
\centering
\includegraphics[width=0.9\linewidth]{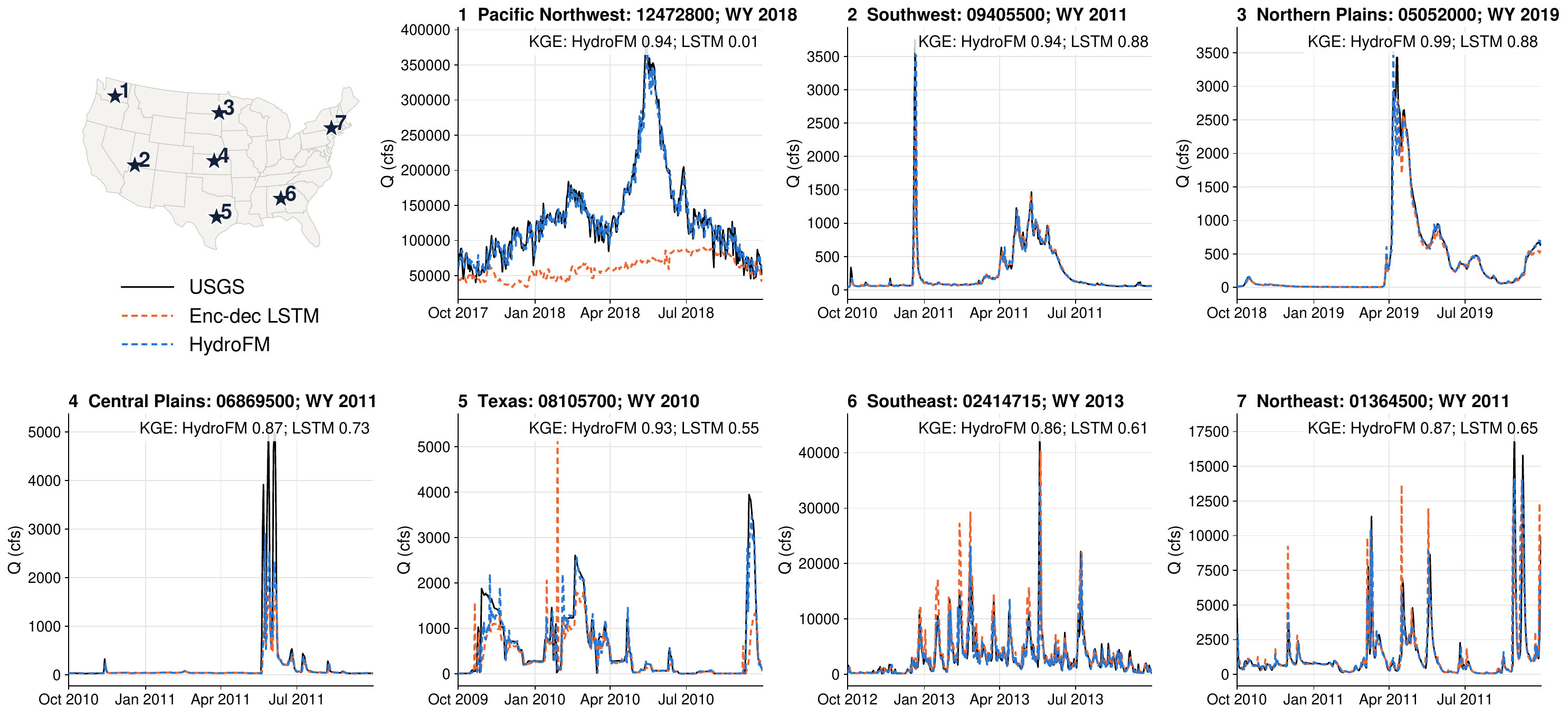}
\caption{Examples of 1-day-ahead streamflow forecasts at seven gauges in different regions of the contiguous United States during the indicated water years. Black curves show observed discharge (USGS), while blue and orange dashed curves show HydroFM and Encoder--Decoder LSTM predictions, respectively. Numbers on the map identify the corresponding gauges; panel annotations give the KGE values for the two models. All predictions use CAMELS-selected checkpoints without additional training on these gauges.}
\label{fig:yangyuan-results}
\end{figure}

To further examine spatial generalization, Figure~\ref{fig:yangyuan-results} presents representative hydrographs from seven USGS gauges selected from the 1,788-gauge transfer evaluation set, spanning different regions of the contiguous United States. We compare HydroFM with the Encoder--Decoder LSTM, a strong baseline on the CAMELS temporal holdout, using the checkpoints selected on CAMELS without further adaptation. HydroFM achieves higher KGE at all seven gauges and more closely follows observed discharge in several cases. The difference is particularly pronounced in the Pacific Northwest, where the Encoder--Decoder LSTM substantially underestimates a sustained high-flow event. At other gauges, both models capture the main temporal patterns, but HydroFM generally reproduces peak magnitudes more accurately. These examples complement the aggregate results by illustrating HydroFM's improved transfer to previously unseen gauges across diverse hydrological regimes.

\subsection{Performance Variation with Basin Attributes}
\label{sec:results-attributes}

\begin{figure}[t]
\centering
\includegraphics[width=0.9\linewidth]{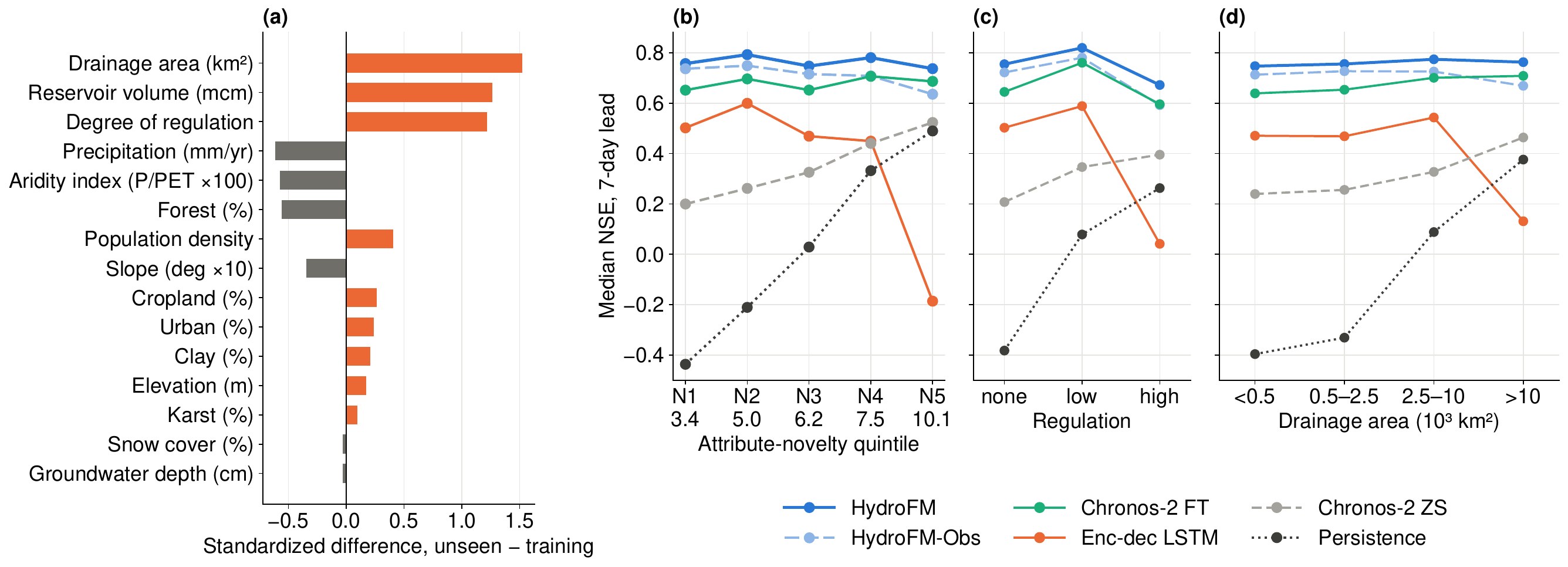}
\caption{Generalization and basin attributes. (a) Standardized differences between unseen and training basins. (b) Median NSE at day 7 by quintile of attribute novelty. (c) Median NSE at day 7 by degree of regulation; low/high splits positive values at their median in the unseen set. (d) Median NSE at day 7 by drainage area.}

\label{fig:static}
\end{figure}

Figures~\ref{fig:gauges}c and~\ref{fig:static}a show that the unseen basins are generally larger, more regulated, and drier than the training basins. We summarize these differences using attribute novelty, a measure of dissimilarity to training basins (Section~\ref{sec:diagnostic}). Despite this shift, HydroFM maintained median day-7 NSE of 0.73--0.79 across novelty quintiles, whereas the LSTM fell to $-0.19$ in the most novel group (Figure~\ref{fig:static}b). HydroFM outperformed Chronos-2 FT in every quintile at both days 7 and 14, although its performance declined with novelty at the longer lead.

The advantage was smaller in basins with more persistent discharge. At day 7, the median paired NSE advantage over fine-tuned Chronos-2 narrowed from 0.090 in the most similar quintile to 0.022 in the most novel quintile. Persistence became more skilful across these groups, and the median paired margin of HydroFM over persistence declined from 1.11 to 0.18. Thus, stable overall NSE coexisted with a smaller improvement beyond recent-flow predictions. The advantage over Chronos-2 FT was also greater in flashier basins (Appendix Figure~\ref{fig:si_gap}).

HydroFM also outperformed fine-tuned Chronos-2 across all regulation groups and in basins larger than 10,000~km$^2$ (Figure~\ref{fig:static}c,d). Without simulated training data, HydroFM-Obs approximately matched fine-tuned Chronos-2 in the strongly regulated group and performed worse in the largest basins. Section~\ref{sec:simmix} examines the contribution of simulated training data to these differences.

\subsection{Contribution of the Simulated Training Data}
\label{sec:simmix}
\begin{figure}[t]
\centering
\includegraphics[width=\linewidth]{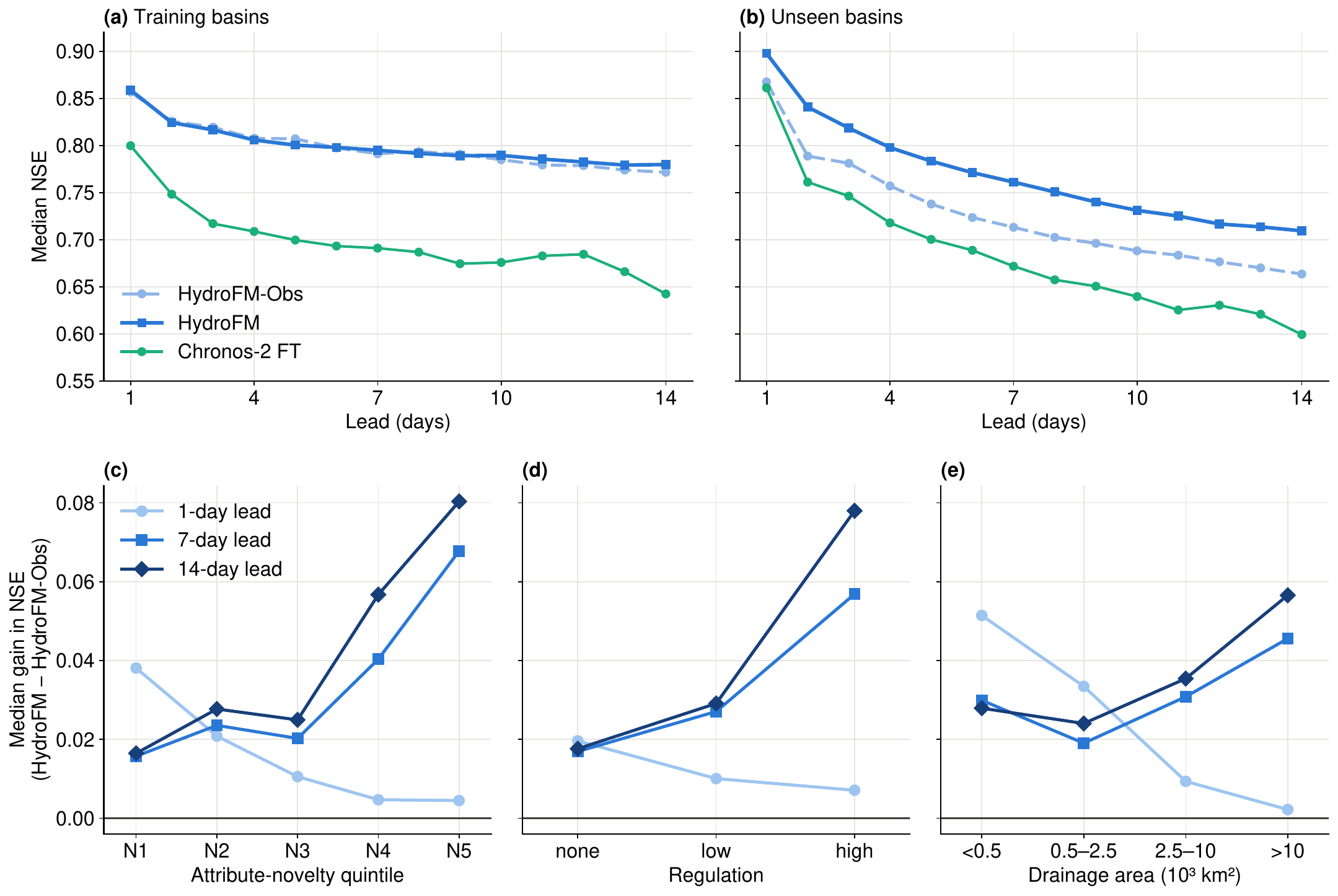}
\caption{Contribution of the simulated training data. Median NSE by lead on (a) the training basins and (b) the unseen basins. (c)--(e) Median paired gain in NSE on the unseen basins at leads of 1, 7, and 14 days, by (c) quintile of attribute novelty, (d) degree of regulation, and (e) drainage area (groups as in Figure~\ref{fig:static}, where the median NSE of each model at day 7 is shown).}

\label{fig:simmix}
\end{figure}

Figure~\ref{fig:simmix}a,b show that adding simulated discharge improved predictions on unseen basins, with little change on the held-out periods of the training basins. HydroFM and HydroFM-Obs use the same architecture, learning rate schedule, and number of training steps. Simulated windows replace observational windows within a fixed training budget, accounting for 35\% of the windows on average over training. The improvement therefore comes from changing the training-data mixture rather than increasing the number of training windows.

On unseen basins, HydroFM achieved higher median NSE than HydroFM-Obs at every lead from 1 to 14 days. At day 7, median NSE increased from 0.713 to 0.763, with improvements at 75\% of gauges. Mixed training also widened the advantage over fine-tuned Chronos-2 and improved probabilistic performance. Median day-7 gains were positive in 17 of the 18 HUC2 regions (Appendix Table~\ref{tab:si_huc2}).

Figure~\ref{fig:simmix}c--e indicate that the distribution of these gains changed with forecast lead. At day 1, gains were largest in basins most similar to the training set and in small basins, and declined with attribute novelty, regulation, and drainage area. Gains were small in the most novel, strongly regulated, and largest basins, where recent discharge was already highly predictive. At 7- and 14-day leads, these patterns largely reversed. The largest gains occurred in the most novel, strongly regulated, and largest basins. At day 7, the median paired gain in the most novel quintile was $+0.066$, compared with $+0.019$ in the most similar quintile. Gains in the most novel and strongly regulated groups increased further at day 14, reaching approximately $+0.08$. In these groups, as well as in the largest basins, mixed training raised median day-7 NSE above fine-tuned Chronos-2, whereas HydroFM-Obs was close to or below that baseline (Figure~\ref{fig:static}b--d). The benefit of simulations in these basins was therefore most apparent at longer leads.

Median paired day-7 gains were positive both at gauges whose outlets were represented in the simulation training data and at the remaining gauges. Most unseen gauges belonged to the former group (1,661 of 1,788); the implications of this simulation coverage are considered in the Discussion.

\subsection{Probabilistic Performance and Calibration}
\label{sec:results-probabilistic}

Beyond deterministic forecasting accuracy, we examine the quality of probabilistic predictions through CRPS and prediction-interval coverage. HydroFM achieves the lowest CRPS across all forecast leads on unseen basins, while performing comparably to the strongest baselines on the CAMELS temporal holdout (Appendix Figures~\ref{fig:nine-models-590} and~\ref{fig:nine-models-1788}).

Despite its strong CRPS performance, HydroFM's prediction intervals exhibit undercoverage in both settings. The median gauge-level coverage of the nominal 50\% interval decreases from approximately 0.47 at lead 1 to 0.43 at lead 14 on the CAMELS training basins, and from 0.44 to 0.40 on unseen basins. Although HydroFM generally achieves higher coverage than HydroFM-obs on unseen basins, both remain below the nominal level. These results highlight a gap between overall probabilistic forecasting performance and interval calibration.

%% file: arxiv_sections/discussion.tex
\section{Discussion}
\label{sec:discussion}
\paragraph{Adapting general temporal representations.}
Our results suggest that the value of temporal pretraining depends on how the model is adapted to the hydrological task. Fine-tuning on hydrological observations substantially improved both time-series foundation models, but neither matched the task-specific encoder--decoder LSTM under the one-year context used here (Section~\ref{sec:results-zeroshot-ft}). HydroFM builds on the same pretrained Chronos-2 backbone as the fine-tuned baseline, but combines a forcing-driven recurrent decoder and bounded attribute conditioning with simulation-assisted training. It achieved performance comparable to the LSTM on held-out periods in the training basins and higher skill on unseen basins. These comparisons support an approach to hydrological adaptation that addresses both how predictions are generated from pretrained representations and which watershed conditions are represented during training.

\paragraph{The role of uncalibrated simulations.}
Replacing part of the observational training windows with SWAT+ simulations improved predictions on unseen basins across all evaluated leads, while leaving performance on the training basins largely unchanged. The number of training windows was fixed, so these gains resulted from changing the training-data mixture without increasing the training budget. This result is consistent with previous findings on the value of basin diversity for cross-catchment learning \citep{kratzert2024never,fang2022synergy} and the use of process simulations in lake temperature prediction \citep{read2019process} and aquatic foundation models \citep{yu2025pgfm,neog2026lakefm}.

The simulations may help in two ways: by broadening the watershed conditions represented in training and by providing simulated hydrographs for the target basins. Most evaluation gauges had outlets represented in the simulation training set. These simulations were not calibrated against local discharge observations and ended five years before the test period, but they still exposed the model to simulated responses of the evaluated basins. Gains were also positive at gauges without a matching simulated outlet, although these basins may overlap hydrologically with simulated watersheds and differ from the represented group in size, regulation, and novelty. However, the current comparison cannot separate these two sources of benefit. 

\paragraph{Dependence on basin attributes and forecast lead.}
The benefit of simulated training data was particularly evident in basins poorly represented by the observational training set. HydroFM-Obs approximately matched fine-tuned Chronos-2 in strongly regulated basins and performed worse in the largest basins, whereas HydroFM outperformed it in both groups (Section~\ref{sec:results-attributes}). This is consistent with the difficulty of transferring models trained mainly on small, weakly regulated catchments to other river systems \citep{ouyang2021reservoirs}. HydroFM also outperformed fine-tuned Chronos-2 across all attribute-novelty quintiles, with little variation in its median day-7 NSE. However, persistence skill increased with novelty, so HydroFM's margin over persistence narrowed. Its stable NSE therefore masks a smaller gain over predictions based on recent discharge in the most novel basins.

The contribution of simulations also depended on forecast lead. Figure~\ref{fig:simmix}c--e show that at day 1, gains were largest in small basins and those most similar to the training set; at days 7 and 14, they were largest in the most novel, strongly regulated, and largest basins. One possible explanation is that recent discharge already provides a strong prediction of next day flow in large, slowly varying rivers. As lead time increases, subsequent meteorological forcing becomes more important, and simulated sequences may help the model represent responses missing from the observational training data. 

\paragraph{Context length.}
Our main comparisons use a 365-day context and additional experiments with zero-shot Chronos-2 in Appendix~\ref{app:context-length} showed substantial improvements with longer histories, particularly at longer leads, although extending the context to 8,192 days did not improve on the 2,048- and 4,096-day settings. Longer histories may provide examples of seasonal and event responses absent from a one-year window, making context length an important consideration when interpreting zero-shot performance. The German Chronos-2 study, for example, used 30 years of context to predict one year \citep{ansari2026chronos2}. Testing longer contexts for HydroFM and the fine-tuned baselines would clarify whether they benefit similarly and whether their relative performance changes.

\paragraph{Limitations.}
The reported skill applies to gauged-basin hindcasts using observed future meteorological forcing and one year of local discharge history. Operational forecasting introduces errors in future weather inputs, while ungauged prediction requires inference without local discharge observations; performance under both conditions remains to be tested. Finally, prediction intervals remained below nominal coverage despite improved probabilistic scores (Section~\ref{sec:results-probabilistic}). Therefore, further evaluation with forecast meteorology and interval recalibration are needed before operational use.

\paragraph{Toward a hydrological foundation model.}
Foundation models are intended to support reuse and adaptation across settings and tasks \citep{bommasani2021opportunities}. HydroFM advances this direction by connecting a broadly pretrained temporal encoder with hydrological task adaptation and simulation-assisted training. Its performance at basins whose discharge observations were excluded from training supports the value of this approach for cross-basin prediction. The current evaluation, however, is limited to streamflow hindcasting in gauged basins and does not establish reuse across variables or tasks. Testing whether the adapted encoder improves water quality prediction with limited additional training would provide a direct assessment of such reuse. Extending the evaluation to ungauged basins and training with simulations from different process-based models would further clarify the conditions under which this approach remains effective.

%% file: arxiv_sections/conclusions.tex
\section{Conclusions}
\label{sec:conclusions}
We developed HydroFM to adapt a pretrained time-series model for streamflow prediction through hydrological task specialization and joint learning from observations and uncalibrated process-based simulations across the CONUS. In 1--14-day hindcasts, HydroFM achieved performance comparable to a specialized encoder--decoder LSTM on held-out periods in the training basins and substantially higher skill in unseen basins. It also outperformed fine-tuned Chronos-2 at most evaluated basins in both deterministic and probabilistic scores. Replacing part of the observational training windows with simulations improved performance on unseen basins while leaving performance on the training basins largely unchanged, demonstrating a benefit from simulated data within a fixed training budget.

The contribution of simulations depended on basin characteristics and forecast lead. Gains were largest in small basins and those most similar to the training set at day 1, but shifted toward large, strongly regulated, and more novel basins at longer leads. These findings show that uncalibrated process-based simulations can provide useful information for prediction beyond the observational training network. HydroFM provides an important step toward a hydrological foundation model by bringing together temporal pretraining, hydrological task adaptation, and simulation-assisted learning.

%% file: arxiv_sections/acknowledgments.tex
\section*{Acknowledgments}
X.L. was supported by the Eric and Wendy Schmidt AI in Science Postdoctoral Fellowship, a program of Schmidt Sciences. 

%% file: arxiv_sections/appendix.tex
\section{Basin Selection Criteria}
\label{app:basin-selection}

\paragraph{CAMELS training basins.}
The 590 training basins were selected from 674 USGS streamflow records included in CAMELS. Selection required sufficient historical observations, available static catchment attributes, valid drainage areas, and matching Daymet meteorological forcings. We further required coverage of the evaluation period (2010--2014), at least 365 days of preceding history, and no more than 100 missing observations in the test period. These criteria yielded 590 basins for model training and temporal holdout evaluation.

\paragraph{Unseen basins.}
The 2,593 USGS gauges matched to both SWAT and NWM were further screened for spatial transfer evaluation. First, only gauges whose catchment could be matched to a single, unambiguous outlet sub-basin in HydroATLAS were retained, as detailed below. Second, gauges were required to have at least two valid forecast origins during October 2009--December 2019, each with complete streamflow observations over the 365-day historical context and complete Daymet covariates over the historical context and 14-day forecast horizon. Finally, gauges overlapping with the CAMELS training basins were excluded, leaving 1,788 unseen basins.

\subsection{HydroATLAS outlet matching}
\label{app:outlet_matching}

Most HydroATLAS attributes were aggregated as area-weighted averages over the
BasinATLAS sub-basins intersecting each gauge watershed. Pour-point attributes
(\texttt{dis\_m3\_pmn}, \texttt{dis\_m3\_pmx}, \texttt{dis\_m3\_pyr},
\texttt{lkv\_mc\_usu}, \texttt{rev\_mc\_usu}, \texttt{ria\_ha\_usu},
\texttt{riv\_tc\_usu}, \texttt{pop\_ct\_usu}, and \texttt{dor\_pc\_pva}),
however, describe conditions at a sub-basin outlet and cannot be meaningfully
averaged or summed. These attributes were therefore taken from a single outlet
sub-basin identified for each watershed.

Each watershed polygon was overlaid with BasinATLAS sub-basins (level~12 for
watersheds up to 50,000~km$^2$ and coarser levels for larger watersheds).
Using the \texttt{NEXT\_DOWN} topology, the intersected area of each sub-basin
was accumulated downstream through the connected network. A sub-basin was
considered a candidate outlet if
(i) its upstream drainage area differed from the watershed area by no more
than 20\%;
(ii) at least 50\% of its own sub-basin polygon lay within the watershed;
(iii) the accumulated intersected area covered at least 90\% of both the
watershed area and the candidate's upstream drainage area; and
(iv) neither coverage ratio exceeded 1.02, which excluded candidates whose
accumulated area exceeded what the geometric differences between datasets
could explain.
Among the candidates, the furthest-downstream one on each river chain was
selected. A watershed received the status \texttt{approximate\_match} only
when exactly one such outlet remained and all pour-point attributes at that
outlet were valid (finite and non-negative).

Gauges were excluded if no candidate satisfied the criteria, if more than one
candidate remained on separate chains, if the topology contained cycles, or if
any pour-point attribute was missing.

\section{Additional Experimental Details}
\label{app:experimental-details}

\subsection{Data Preprocessing Details}
\label{app:preprocessing-details}

\paragraph{Streamflow transformation.}
Observed discharge $Q_t$ in cubic feet per second (cfs) is converted to specific discharge $q_t$ in mm/day using basin drainage area $A$ in km$^2$:
\begin{equation}
    q_t = 2.446576\,\frac{Q_t}{A}.
    \label{eq:app-specific-discharge}
\end{equation}
For simulated discharge expressed in m$^3$/day, specific discharge is computed as $q_t=Q_t/(1000A)$. Both sources are transformed using $\log(q_t+0.01)$ and standardized separately using their respective training-set means and standard deviations. Predictions are converted back to discharge in cfs for evaluation.

\paragraph{Dynamic covariates.}
The six Daymet variables are day length, precipitation, shortwave radiation, maximum and minimum temperature, and vapor pressure. Precipitation is log-transformed, while the remaining meteorological variables are used without nonlinear transformation. All meteorological variables are standardized independently using training-period statistics. The two day-of-year features are defined as $\sin(2\pi d/365)$ and $\cos(2\pi d/365)$, where $d$ denotes the zero-based day of year. Table~\ref{tab:preprocessing} summarizes these transformations.

\begin{table}[t]
    \centering
    \small
    \caption{Preprocessing of dynamic covariates. Z-score statistics are computed from the training period.}
    \label{tab:preprocessing}
    \begin{tabular}{lll}
        \toprule
        Variable & Transformation & Global scaling \\
        \midrule
        Precipitation & $\log(p+0.1)$ & Z-score \\
        Other five Daymet variables & None & Z-score \\
        Day-of-year features & Sine and cosine & None \\
        \bottomrule
    \end{tabular}
\end{table}

\paragraph{Static attributes.}
Static attributes are standardized feature-wise using statistics computed from the observed CAMELS training basins and simulated watersheds. Missing values and constant features are assigned zero after standardization.

\paragraph{Missing observations.}
Only short interior gaps are interpolated for model inputs. Single-day gaps in meteorological covariates are filled by linear interpolation in the transformed and standardized space (log-transformed for precipitation), while discharge gaps of up to three consecutive days are interpolated in log space. Forecast origins are retained only when the required historical context is complete after interpolation. Interpolated discharge values are never used as evaluation targets; each forecast lead is scored only when its corresponding observed discharge is available.

\subsection{Baseline Architectures and Training Configurations}
\label{app:baseline-details}

All trainable models are trained for 800,000 updates, with checkpoints selected according to Eq.~\eqref{eq:exp-selection}. Zero-shot baselines are evaluated using their released pretrained weights. Effective batch size denotes the number of forecasting windows per optimizer update, including gradient accumulation. Unless otherwise specified, training uses random seed 42, gradient-norm clipping at 1, and the masked scaled pinball loss defined in Eq.~\eqref{eq:riverfm-loss}.

\paragraph{MultiHeadForecastLSTM.}
We follow the direct multi-horizon forecasting architecture implemented in NeuralHydrology~\citep{kratzert2022neuralhydrology}. A single-layer LSTM with hidden size 128 encodes historical discharge, dynamic covariates, and static basin attributes broadcast across the historical sequence. The final hidden state is combined with known future covariates and passed through a linear projection to produce lead-specific representations of dimension 128. A shared monotonic head then produces 21 quantiles per lead without recurrent rollout.

The forget-gate bias is initialized to 3, the feed-forward layers use NeuralHydrology's uniform initialization, and dropout is disabled. Training uses Adam with zero weight decay, an effective batch size of 24, and a peak learning rate of $10^{-3}$, with 1\% warmup followed by linear decay.

\paragraph{Encoder--Decoder LSTM.}
The encoder and decoder each comprise two LSTM layers with hidden size 128 and inter-layer dropout of 0.1. The encoder receives historical discharge, eight dynamic covariates, and static attributes broadcast over time. The decoder uses known future covariates and static attributes at each forecast lead, without feeding previous discharge predictions back into the recurrence. A monotonic prediction head produces 21 quantiles per lead.

Training uses AdamW~\citep{loshchilov2019adamw} with zero weight decay and an effective batch size of 24, accumulated from four microbatches of six windows. The learning rate peaks at $10^{-3}$ after a 1\% warmup and decays linearly over training.

\paragraph{PatchTST (adapted).}
Our implementation builds on PatchTST~\citep{nie2023patchtst}, using a channel-mixing configuration with additional inputs for future covariates and static basin attributes. Historical target flow is instance-normalized and partitioned into patches of length 16 and stride 8, together with eight dynamic covariates. Known future covariates are represented by an additional token, while projected static attributes are added to the input tokens.

The Transformer has three layers, model dimension 128, 16 attention heads, feed-forward dimension 256, and dropout 0.2. A flattened prediction head produces 14 lead-specific outputs, each parameterized as 21 monotonically ordered quantiles. Instance normalization is inverted before computing the loss.

Training uses AdamW with weight decay $10^{-4}$, an effective batch size of 24, and a peak learning rate of $10^{-4}$, with 1\% warmup followed by linear decay.

\paragraph{Chronos-2.}
The zero-shot baseline uses the released Chronos-2 forecasting model~\citep{ansari2025chronos2} without parameter updates. Historical discharge and eight dynamic covariates are provided as a multivariate group. Fine-tuning uses low-rank adaptation (LoRA)~\citep{hu2022lora}, with rank 8 and $\alpha=16$, applied to the query, key, value, and output attention projections and the output patch embedding. All other pretrained parameters remain frozen.

Fine-tuning uses AdamW, a peak learning rate of $10^{-5}$, and a 1\% warmup followed by linear decay. Four microbatches of six windows yield an effective batch size of 24.

\paragraph{TimesFM-3.}
We use TimesFM-3~\citep{jain2026timesfm3} with historical discharge and dynamic covariates, including known future values. The zero-shot baseline uses the released pretrained weights. Fine-tuning applies LoRA to all linear layers, including attention, feed-forward, and output layers, with rank 4, $\alpha=8$, and dropout 0.05. The pretrained parameters remain frozen, and the adapters are initialized to preserve the initial pretrained predictions.

Fine-tuning uses AdamW, a learning rate of $10^{-4}$, and a batch size of 8. The training objective uses the nine native quantile levels $0.1,\ldots,0.9$.

\paragraph{HydroFM and HydroFM-obs.}
Both variants use the architecture described in Section~\ref{sec:architecture}. The pretrained Chronos-2 backbone remains frozen and is adapted through attention LoRA modules, while the bridge, cross-attention, recency GRU, recurrent decoder, static correction, and quantile head are trained jointly from scratch. HydroFM incorporates SWAT+ simulated discharge during training, whereas HydroFM-obs uses observed discharge only. Both variants share the same architecture and training configuration.

Training uses AdamW with zero weight decay. The encoder LoRA adapters use a learning rate of $10^{-5}$, the bridge and cross-attention use $5\times10^{-4}$, and the recency GRU, recurrent decoder, static correction, and quantile head use $3\times10^{-4}$. A 1\% warmup is followed by linear learning-rate decay. Four accumulated microbatches of six windows yield an effective batch size of 24.

\subsection{Additional Evaluation Metrics}
\label{app:metric-definitions}

In addition to NSE, KGE$'$, and CRPS defined in Section~\ref{sec:exp-metrics}, we report nine additional metrics to characterize point-forecast accuracy, flow-regime biases, and probabilistic calibration. All metrics use discharge in cfs and follow the gauge-level, lead-wise aggregation described in the main text. Let $y_t$ denote observed discharge and $\hat y_t$ the predicted median over valid evaluation days, with $n$ valid pairs and corresponding means $\mu$ and population standard deviations $\sigma$.

\paragraph{Root mean squared error (RMSE).}
RMSE is defined as
\begin{equation}
    \mathrm{RMSE}
    =\sqrt{\frac{1}{n}\sum_t(y_t-\hat y_t)^2}.
    \label{eq:app-rmse}
\end{equation}
Lower values indicate better accuracy. RMSE requires at least one valid pair.

\paragraph{KGE, correlation, and variability ratios.}
In addition to KGE$'$, we report the original Kling--Gupta efficiency (KGE)~\citep{gupta2009decomposition}, Pearson correlation $r$, the standard-deviation ratio $\alpha$, and the coefficient-of-variation ratio $\gamma$. Using the notation of Section~\ref{sec:exp-metrics}, we define
\begin{equation}
    \alpha=\frac{\sigma_{\hat y}}{\sigma_y},
    \qquad
    \mathrm{KGE}
    =1-\sqrt{(r-1)^2+(\alpha-1)^2+(\beta-1)^2}.
    \label{eq:app-kge}
\end{equation}
Higher KGE and correlation are preferable, while the ideal values of $\alpha$ and $\gamma$ are one. Undefined scores are excluded from aggregation.

\paragraph{Flow bias metrics.}
We evaluate systematic prediction bias using percent bias (PBIAS), high-flow bias (FHV), and low-flow bias (FLV).

PBIAS measures the overall relative bias:
\begin{equation}
    \mathrm{PBIAS}
    =100\,\frac{\sum_t(\hat y_t-y_t)}{\sum_t y_t}.
    \label{eq:app-pbias}
\end{equation}

FHV measures bias in the highest 2\% of observed and predicted flow-duration curves, sorted independently in descending order~\citep{yilmaz2008diagnostic}. Denoting these segments by $y^{\mathrm{high}}$ and $\hat y^{\mathrm{high}}$, respectively,
\begin{equation}
    \mathrm{FHV}
    =100\,\frac{\sum(\hat y^{\mathrm{high}}-y^{\mathrm{high}})}
    {\sum y^{\mathrm{high}}}.
    \label{eq:app-fhv}
\end{equation}

FLV characterizes bias in the lowest 30\% of the flow-duration curves~\citep{yilmaz2008diagnostic}. Zero observed flows and nonpositive predicted flows are replaced by $10^{-6}$ before taking logarithms. For each low-flow segment $v$, define
\begin{equation}
    L(v)=\sum_{i\in\mathcal{I}_{\mathrm{low}}}
    \left(
    \log v_i-
    \min_{j\in\mathcal{I}_{\mathrm{low}}}\log v_j
    \right).
\end{equation}
We then compute
\begin{equation}
    \mathrm{FLV}
    =-100\,\frac{L(\hat y)-L(y)}{L(y)+10^{-6}}.
    \label{eq:app-flv}
\end{equation}

Positive PBIAS and FHV indicate overprediction, while positive FLV indicates less logarithmic spread in predicted low flows than in observed low flows. All three metrics are ideally zero. PBIAS and FHV are undefined when their respective observed denominators are zero.

\paragraph{Prediction-interval coverage.}
We evaluate calibration using the empirical coverage of the nominal 50\% prediction interval (PICP$_{50}$):
\begin{equation}
    \mathrm{PICP}_{50}
    =\frac{1}{n}\sum_t
    \mathbf{1}\!\left[
    \hat q_{t,0.25}\le y_t\le\hat q_{t,0.75}
    \right].
    \label{eq:app-picp}
\end{equation}
Coverage is computed over days with finite observations and interval bounds. Its nominal value is 0.5, with deviations indicating interval miscalibration. TimesFM-3 quantiles are interpolated as described in Section~\ref{sec:exp-metrics}.

RMSE and CRPS are expressed in cfs; NSE, KGE, KGE$'$, $r$, $\alpha$, and $\gamma$ are dimensionless; and PBIAS, FHV, and FLV are expressed as percentages.

\section{Additional Performance Comparisons}
\label{app:additional-results}

\subsection{Performance Across Forecast Leads}

\begin{figure}[H]
    \centering
    \includegraphics[width=\linewidth]{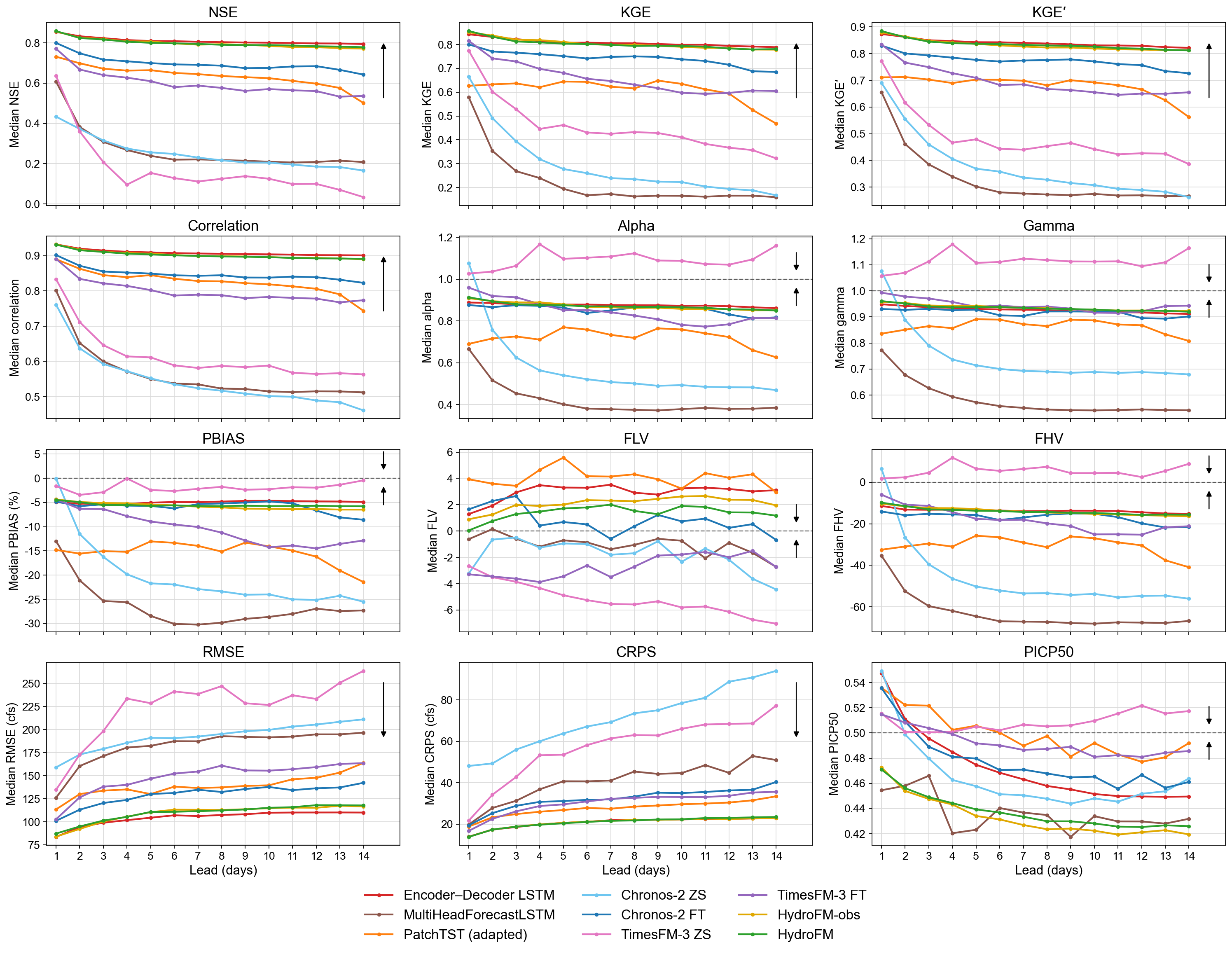}
    \caption{Performance of nine models across all 14 forecast
    leads on the CAMELS training basins during the temporal
    holdout period. Each panel shows the median
    gauge-level score for one evaluation metric. Arrows indicate
    the preferred direction, and dashed horizontal lines denote
    reference values where applicable. KGE and KGE$'$ represent
    the original and modified Kling--Gupta efficiencies,
    respectively.}
    \label{fig:nine-models-590}
\end{figure}

\begin{figure}[H]
    \centering
    \includegraphics[width=\linewidth]{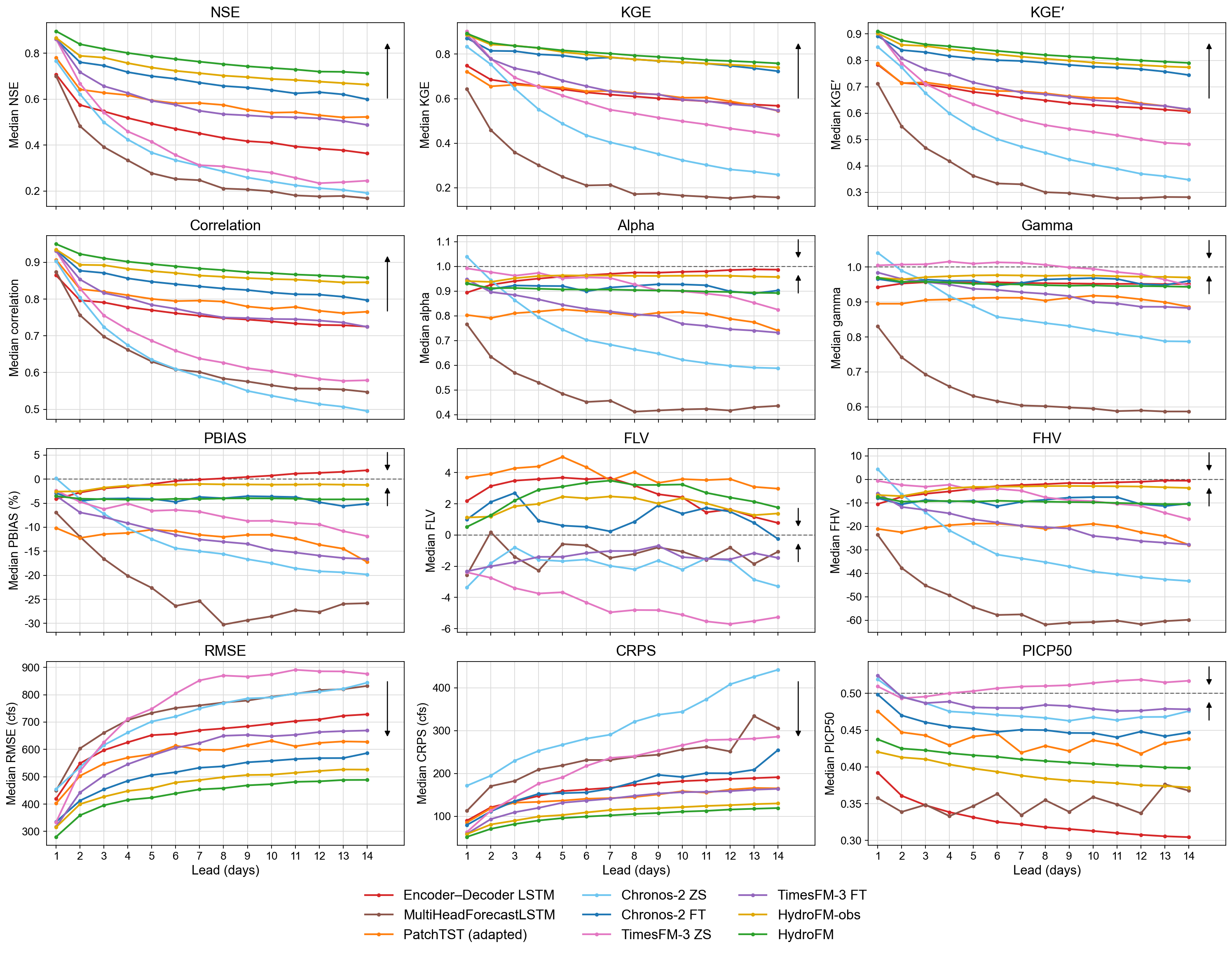}
    \caption{Performance of the same nine models across all 14
    forecast leads on the 1,788 unseen basins,
    without further training or adaptation. Metrics and
    aggregation follow Figure~\ref{fig:nine-models-590}.}
    \label{fig:nine-models-1788}
\end{figure}

Figures~\ref{fig:nine-models-590} and~\ref{fig:nine-models-1788}
present the performance of all nine models across 14 forecast
leads and 12 evaluation metrics. On the CAMELS training basins,
HydroFM performs comparably to the Encoder--Decoder LSTM and
outperforms the evaluated time-series foundation model baselines
on the primary metrics. On unseen basins, HydroFM demonstrates
a more pronounced advantage, particularly in NSE, KGE$'$,
and CRPS. The remaining metrics provide complementary
assessments of forecast accuracy, flow-regime biases, and
probabilistic calibration.

\subsection{Lead-Wise Pairwise Comparison}

\begin{figure}[H]
    \centering
    \includegraphics[width=\linewidth]{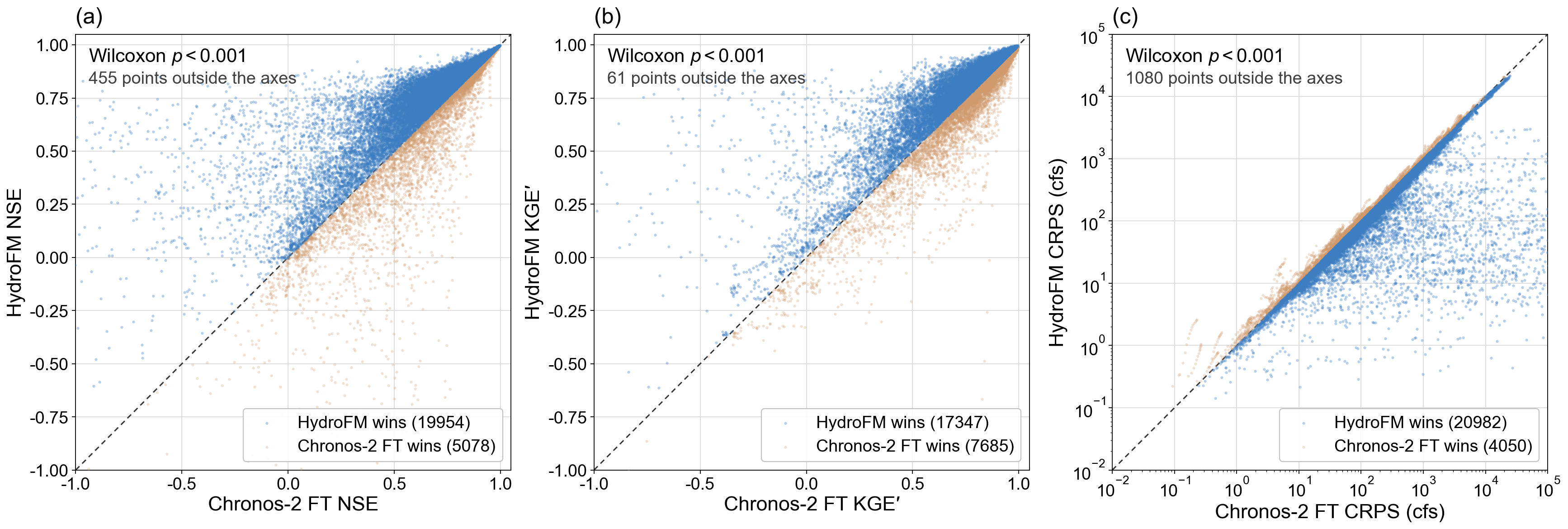}
    \caption{Lead-wise comparison of HydroFM and fine-tuned
    Chronos-2 on the 1,788 unseen basins. Each point represents
    one gauge--lead pair. The dashed diagonal indicates equal
    performance; points above the line favor HydroFM for NSE
    and KGE$'$, while points below the line favor HydroFM for
    CRPS. Win counts include points outside the plotted axes.
    Wilcoxon signed-rank $p$-values shown in the panels are
    descriptive, as forecast leads within each gauge are
    correlated. Primary statistical tests are reported in
    Figure~\ref{fig:chronos-hydrofm-mean}.}
    \label{fig:chronos-hydrofm-lead}
\end{figure}

Figure~\ref{fig:chronos-hydrofm-lead} complements the
gauge-level comparison in Figure~\ref{fig:chronos-hydrofm-mean}
by showing individual gauge--lead pairs. HydroFM outperforms
fine-tuned Chronos-2 on the majority of pairs across NSE,
KGE$'$, and CRPS, consistent with the gauge-level results.

\section{Effect of Historical Context Length}
\label{app:context-length}

We investigate the effect of historical context length on zero-shot Chronos-2~\citep{ansari2025chronos2}, considering windows of 365, 2,048, 4,096, and 8,192 days. 
To ensure a consistent comparison, all four context lengths are evaluated on the same 574 CAMELS training basins with sufficient history for the longest (8,192-day) context, as well as the 1,788 unseen basins.

\begin{figure}[H]
    \centering
    \includegraphics[width=\linewidth]{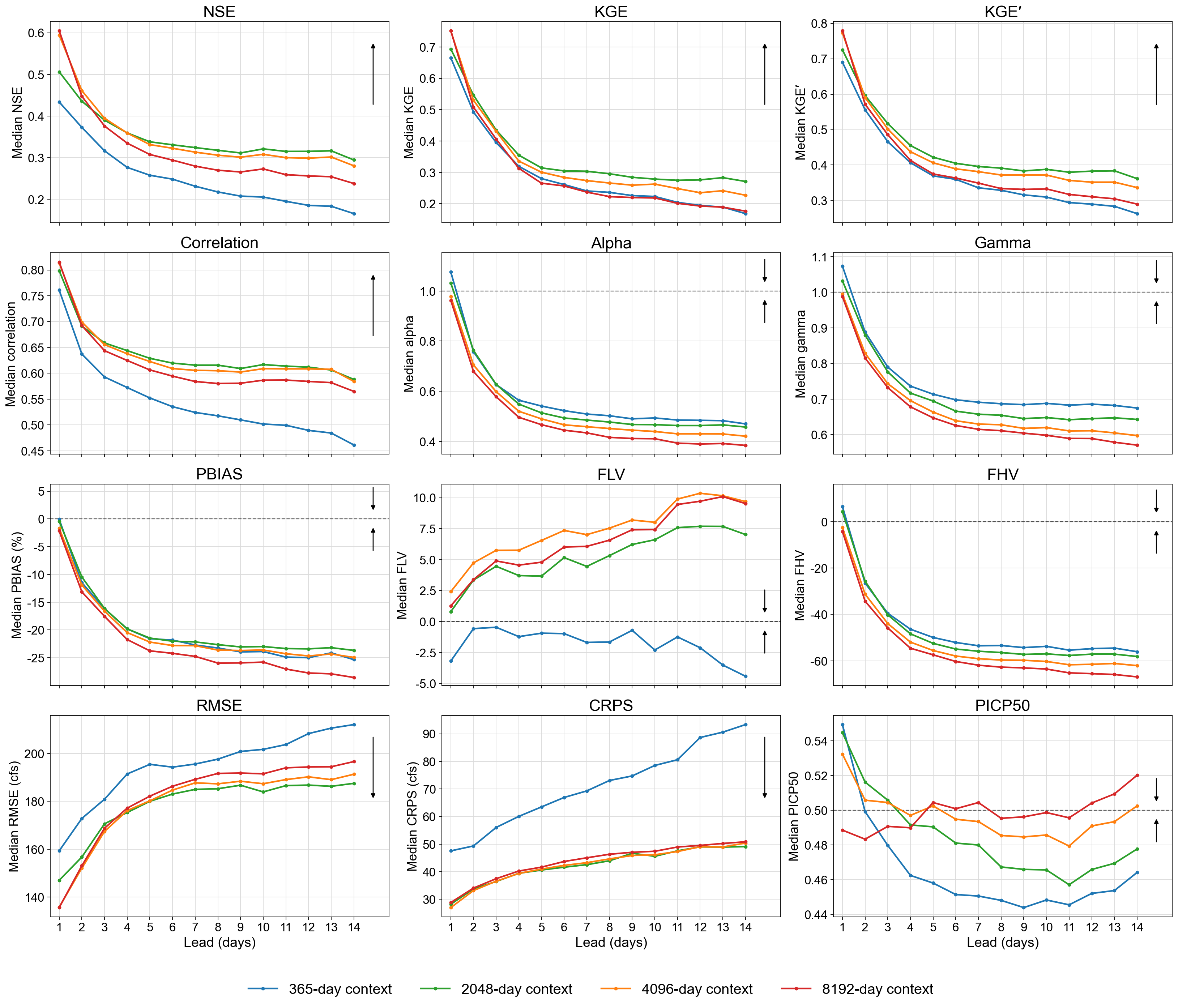}
    \caption{Effect of historical context length on zero-shot Chronos-2 across 574 CAMELS training basins with sufficient history for an 8,192-day context. All four context lengths are evaluated on the same basins during the temporal holdout period. Each panel shows the median gauge-level score by forecast lead. Arrows indicate preferred directions, and dashed horizontal lines mark reference values where applicable.}
    \label{fig:chronos2-ctx-590}
\end{figure}

\begin{figure}[H]
    \centering
    \includegraphics[width=\linewidth]{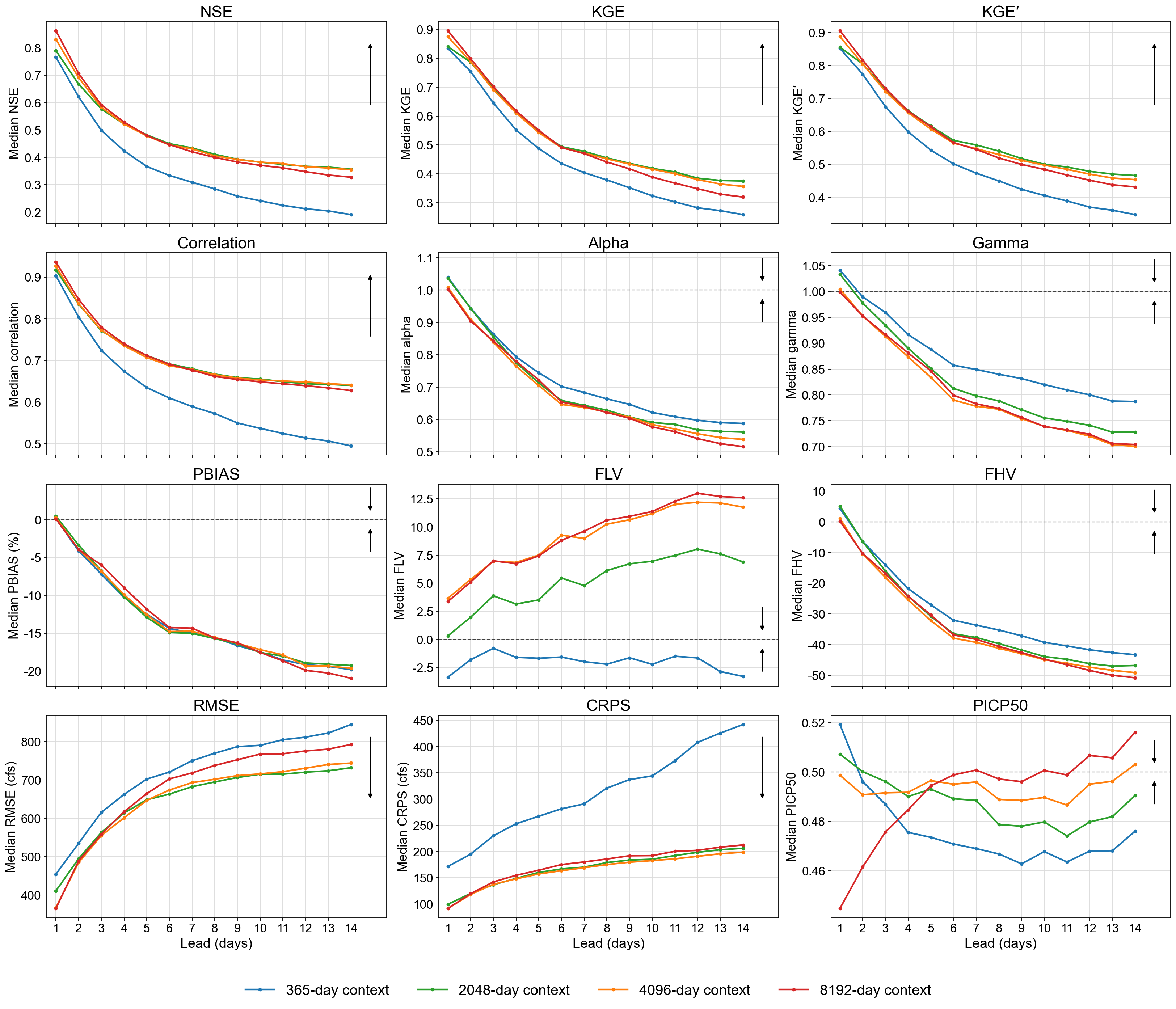}
    \caption{Effect of historical context length on zero-shot Chronos-2 across the 1,788 unseen basins. All four context lengths are evaluated on the same set of basins. Metrics and aggregation follow Figure~\ref{fig:chronos2-ctx-590}.}
    \label{fig:chronos2-ctx-1788}
\end{figure}

Figures~\ref{fig:chronos2-ctx-590} and~\ref{fig:chronos2-ctx-1788} show that extending the context beyond 365 days substantially improves forecasting performance, particularly at longer leads. However, the improvements are not monotonic with context length. On both evaluation sets, the 2,048- and 4,096-day settings generally achieve higher NSE and KGE$'$ and lower CRPS than the 8,192-day setting at longer leads. These results suggest that longer historical contexts can benefit zero-shot hydrological forecasting, although extending the context further does not necessarily improve performance.

HydroFM uses a 365-day historical context in the present study. Whether its adapted architecture can similarly benefit from longer histories remains an open question.

\section{Performance Variation with Basin Attributes}
\label{app:basin-attributes}
\begin{figure}[h]
  \centering
  \includegraphics[width=\linewidth]{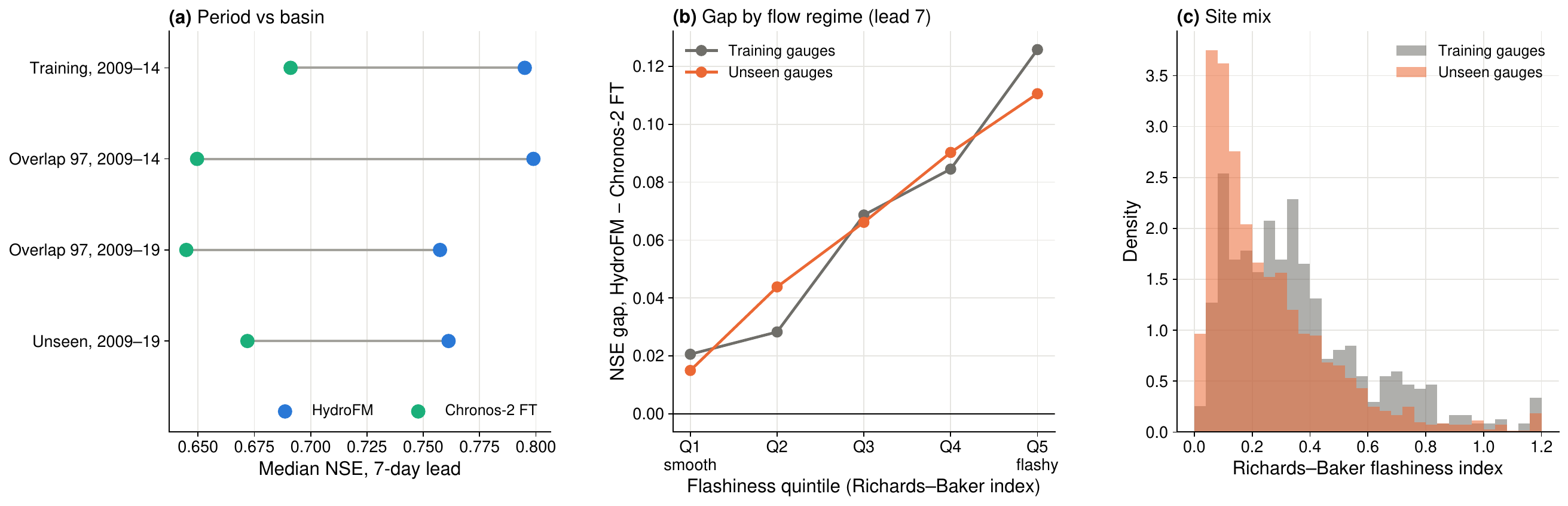}
  \caption{HydroFM vs Chronos-2 FT. (a) Median NSE at a 7-day lead on training basins, the 97 overlap basins over both periods and unseen basins. (b) Median per-gauge difference by flashiness quintile. (c) Flashiness distribution of training and unseen basins.}
  \label{fig:si_gap}
\end{figure}
\clearpage
\section{Contribution of the Simulated Training Data}
\label{app:sim-contribution}
\begin{table}[h]
\centering
\footnotesize
\setlength{\tabcolsep}{3pt}
\caption{Gain from simulated training data by HUC2 region, measured as the paired NSE difference between HydroFM and HydroFM-Obs at a 7-day lead on unseen basins.}
\label{tab:si_huc2}
\begin{tabular}{llrlrrrrr}
\toprule
\multicolumn{2}{l}{HUC2 region} & $n$ & Gain [95\% interval] & Better & HydroFM & HydroFM-Obs & Chronos-2 FT & SWAT+\\
\midrule
01 & New England & 56 & $+0.024$ [0.018, 0.036] & 91 & 0.832 & 0.804 & 0.760 & 100\\
02 & Mid-Atlantic & 57 & $+0.065$ [0.037, 0.082] & 81 & 0.810 & 0.740 & 0.704 & 98\\
03 & South Atlantic-Gulf & 96 & $+0.046$ [0.030, 0.057] & 92 & 0.822 & 0.761 & 0.732 & 96\\
04 & Great Lakes & 69 & $+0.039$ [0.027, 0.047] & 87 & 0.830 & 0.790 & 0.769 & 96\\
05 & Ohio & 145 & $+0.043$ [0.041, 0.048] & 92 & 0.823 & 0.784 & 0.737 & 87\\
06 & Tennessee & 20 & $+0.035$ [0.023, 0.043] & 80 & 0.859 & 0.837 & 0.790 & 85\\
07 & Upper Mississippi & 185 & $+0.027$ [0.022, 0.034] & 80 & 0.807 & 0.765 & 0.719 & 95\\
08 & Lower Mississippi & 30 & $+0.032$ [0.014, 0.084] & 83 & 0.786 & 0.753 & 0.664 & 100\\
09 & Souris-Red-Rainy & 29 & $+0.014$ [$-$0.005, 0.041] & 66 & 0.810 & 0.815 & 0.720 & 100\\
10 & Missouri & 290 & $+0.012$ [0.008, 0.022] & 60 & 0.688 & 0.658 & 0.606 & 94\\
11 & Arkansas-White-Red & 182 & $+0.043$ [0.019, 0.074] & 68 & 0.622 & 0.530 & 0.541 & 91\\
12 & Texas-Gulf & 138 & $+0.081$ [0.051, 0.137] & 75 & 0.447 & 0.347 & 0.399 & 88\\
13 & Rio Grande & 36 & $+0.020$ [0.000, 0.074] & 67 & 0.194 & 0.116 & 0.103 & 92\\
14 & Upper Colorado & 95 & $+0.005$ [0.001, 0.012] & 62 & 0.828 & 0.818 & 0.808 & 89\\
15 & Lower Colorado & 63 & $-0.004$ [$-$0.013, 0.042] & 48 & 0.356 & 0.322 & 0.229 & 79\\
16 & Great Basin & 75 & $+0.038$ [0.024, 0.082] & 83 & 0.833 & 0.778 & 0.837 & 95\\
17 & Pacific Northwest & 91 & $+0.010$ [0.007, 0.022] & 77 & 0.902 & 0.883 & 0.895 & 98\\
18 & California & 131 & $+0.068$ [0.045, 0.094] & 78 & 0.667 & 0.580 & 0.647 & 94\\
\midrule
\multicolumn{2}{l}{All unseen basins} & 1,788 & $+0.031$ & 75 & & & &\\
\bottomrule
\end{tabular}

\par\smallskip
\begin{minipage}{\linewidth}
\footnotesize
\textit{Note:} $n$ is the number of gauges. Gain is the median of the paired NSE differences (HydroFM - HydroFM-Obs). Brackets give 95\% percentile intervals obtained from 2,000 bootstrap resamples of gauges within each region. The three model columns report median NSE at day 7. Better is the percentage of gauges where HydroFM outperforms HydroFM-Obs. SWAT+ is the percentage of gauges whose outlet HUC12 is included in the simulated watersheds.
\end{minipage}
\end{table}